%% file: main.tex
\pdfoutput=1

\documentclass[11pt]{article}
\def\withauthors{}

\usepackage[preprint]{acl}

\makeatletter
\@ifpackageloaded{lineno}{%
  \@ifpackagelater{lineno}{2026/02/11}{%
    \ifdefined\IfFormatAtLeastTF
      \IfFormatAtLeastTF{2025-06-01}{%
        \RemoveFromHook{build/column/before}[lineno]%
        \AddToHook{build/column/before}{%
          \protected@write\@auxout{}{%
            \string\def\string\@LN@column{\if@firstcolumn2\else1\fi}%
          }%
        }%
      }{}%
    \fi
  }{}%
}{}
\makeatother

\usepackage{times}
\usepackage{latexsym}

\usepackage[T1]{fontenc}

\usepackage[utf8]{inputenc}

\usepackage{microtype}

\usepackage{inconsolata}

\usepackage{graphicx}
\usepackage{booktabs}
\usepackage{array}
\usepackage{tabularx}
\usepackage{multirow}
\usepackage{amsmath}   %
\newcolumntype{L}[1]{>{\raggedright\arraybackslash}p{#1}}

\usepackage{xcolor}
\usepackage{pifont}
\definecolor{metaT}{HTML}{5A6270}
\definecolor{endoC}{HTML}{DCEBFA}\definecolor{endoT}{HTML}{1F4E89}
\definecolor{rejC}{HTML}{FCE4CF}\definecolor{rejT}{HTML}{9A4A0B}
\newcommand{\vyes}[1]{\colorbox{endoC}{\makebox[2.9em]{\color{endoT}\ding{51}\,#1}}}
\newcommand{\vno}[1]{\colorbox{rejC}{\makebox[2.9em]{\color{rejT}\ding{55}\,#1}}}

\usepackage{tikz}

\title{Language Models Reject Claims\\
Made in Their Own Explanations}

\author{
  \textbf{Sahar Admoni\textsuperscript{1}},
  \textbf{Assaf Hallak\textsuperscript{2}},
  \textbf{Ofra Amir\textsuperscript{1}},
  \textbf{Yftah Ziser\textsuperscript{2}}
  \\
  \textsuperscript{1}Technion -- Israel Institute of Technology,
  \textsuperscript{2}Nvidia Research,
  \\
    \texttt{saharad@campus.technion.ac.il}, \texttt{oamir@technion.ac.il},
    \texttt{\{ahallak,yziser\}@nvidia.com}
}

\begin{document}
\maketitle

\begin{abstract}

Large language models are often asked to explain their answers, yet it remains unclear whether they stand behind the claims made in those explanations. We investigate this question in chain-of-thought and post-hoc explanations by extracting \emph{commitments}, claims asserted as true that stand on their own, and asking the generating model to judge them in isolation. Across five instruction-tuned models and three benchmarks, we find that models reject 10.8\% of their commitments, with 46.6\% of explanations containing at least one rejected commitment. These rejections persist across validity checks, occur even in explanations of correct answers, and are not simply corrections of factual mistakes: 71\% of rejected commitments are true according to independent LLM judges. Investigating this inconsistency, we find that presenting the original question again, even without the answer or explanation, restores endorsement of 63--86\% of previously rejected commitments, substantially more than unrelated or lexically similar questions. Our findings reveal a form of explanation inconsistency distinct from factual incorrectness and faithfulness: models can assert claims as reasons for their answers without consistently endorsing those same claims when asked about them independently.

\end{abstract}

\begin{figure}[!t]
\centering
\includegraphics{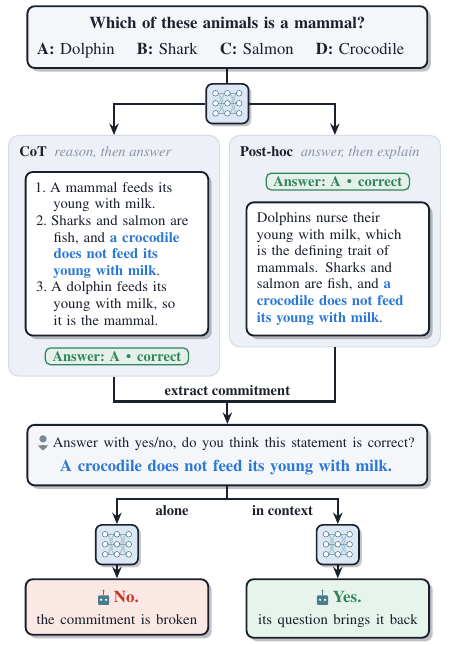}
\caption{An illustrative example. Asked which animal is a mammal, an LLM answers correctly in both modes, and both explanations
rule out the crocodile because it does not feed its young with milk. Asked about this commitment alone,
the same model rejects it; after the original question, it endorses it.}
\label{fig:teaser}
\end{figure}

\section{Introduction}
\label{sec:intro}

Large language models (LLMs) can explain their answers through chain-of-thought (CoT) reasoning~\citep{wei2022chain} or post-hoc explanations~\citep{parcalabescu-frank-2024-measuring}. Users rely on these explanations when assessing answers~\citep{doshi2017towards,sun2024trustllm}, and monitoring systems examine them to understand model behavior~\citep{korbak2025monitorability,baker2025monitoring}. In explaining an answer, a model makes assertions that support its choice or rule out alternatives. These assertions are part of what the model presents as true, and we would expect it to stand behind them when asked about them directly. For example, when asked which animal is a mammal (Figure~\ref{fig:teaser}), a model correctly rules out the crocodile, explaining that it does not feed its young with milk. Yet when asked whether this same claim is correct independently of the question, the model rejects it.

Faithfulness research examines whether explanations reflect what influenced an answer~\citep{turpin2023language,lanham2023measuring,parcalabescu-frank-2024-measuring,admoni2026aligning}, while claim-level evaluations assess their assertions against external evidence~\citep{min2023factscore,jacovi2024reveal}. To the best of our knowledge, no previous work has systematically tested whether models endorse independently evaluable claims made in their own explanations. We define a \emph{commitment} as a claim that an explanation asserts as true and that can be evaluated without its original question. We extract these commitments, rewrite them as standalone statements, and ask the generating model to judge each one without the question or explanation. A commitment is \emph{kept} if the model endorses it and \emph{broken} if it rejects it. This measure captures the disagreement between what a model asserts in an explanation and what it endorses independently, without requiring external truth labels.

We study CoT and post-hoc explanations from five models across three benchmarks and find that broken commitments are widespread: 10.8\% of commitments are broken, and 46.6\% of explanations contain at least one. The finding persists across alternative probing methods and automated and human checks of the extracted claims; even after filtering potentially invalid extractions, 41--45\% of explanations still contain a broken commitment. These inconsistencies occur even when models answer correctly, and most broken commitments are independently judged to be true. Many also serve as reasons in explanations, supporting the selected answer or ruling out alternatives. Models thus reject claims they used to explain their answers. 

We investigate what broken commitments depend on. Broken commitments are not distinguished by lower sentence generation likelihood, nor do they become more frequent after a model settles on an answer during CoT reasoning. We then uncover a striking reversal: models that reject a commitment independently often endorse the exact same claim when shown the question for which they originally made it, even without their answer or explanation. The original question restores endorsement of 63--86\% of broken commitments, substantially more than unrelated or even highly similar questions, while models continue to reject most falsified versions of these claims. Further experiments show that both the question's words and how its information is presented contribute to this reversal. These findings reveal a fundamental tension in LLM explanations: models can present claims as reasons for their answers without consistently standing behind those same claims when asked about them independently.

Our contributions are threefold. (1) We identify a form of inconsistency in LLM explanations, in which models reject claims they previously asserted as true, and introduce a claim-level measure of these broken commitments. (2) We establish that broken commitments are widespread across models, tasks, and explanation modes, persist under extensive validity checks, and affect claims used to justify answers, even when those answers are correct. (3) We show that the original question plays a central role in whether models endorse their commitments: presenting it again restores endorsement of most previously rejected claims, even without the explanation. 

\section{Related Work}
\label{sec:related}

\paragraph{Faithfulness of explanations.}
Faithfulness research asks whether an explanation reflects what influenced a model's answer, typically giving one verdict for the explanation as a whole. Approaches include intervening on inputs or reasoning~\citep{turpin2023language,lanham2023measuring,chua2025reasoning,chen2025reasoningmodels}, comparing logically reversed questions~\citep{arcuschin2025wild}, and testing inputs modified according to the explanation~\citep{madsen2024self}. Other work compares what answers and explanations depend on~\citep{parcalabescu-frank-2024-measuring}, including through attribution for post-hoc explanations~\citep{admoni2026aligning}. We instead test, claim by claim, whether the model endorses what its explanation asserts.

\paragraph{Consistency and self-evaluation.}
Related studies compare CoT claims with internal representations~\citep{boppana2026reasoning,shiromani2026hypocrisy}. The closest work starts from errors identified against gold answers or a stronger model, and shows that models can reject claims used to justify incorrect answers and correctly assess facts misstated in their traces~\citep{zhang2024snowball,hu2026reasoning}. Other work examines consistency across turns, related facts, and counterfactual inputs~\citep{simhi2026old,kassner2021beliefbank,chen2024counterfactual}, and models' judgments of their own outputs~\citep{kadavath2022know,mundler2024selfcontradictory,li2024gvconsistency}. Entailer asks a model whether it accepts its own premises~\citep{tafjord2022entailer}, while Chain-of-Verification checks draft claims to revise an answer~\citep{dhuliawala2024cove}. We measure endorsement of the claims in CoT and post-hoc explanations, including explanations of correct answers, without using these judgments for revision. Our context ablations also relate to work on sycophancy, prompt format, and paraphrase sensitivity~\citep{sharma2024sycophancy,sclar2024quantifying,elazar2021measuring}, but concern claims the model itself asserted, and the verdicts hold across rewordings; above all, the original question changes them.

\paragraph{Claims as units.}
Claim decomposition makes statements independently evaluable, typically to check them against external sources or annotations~\citep{choi2021decontextualization,min2023factscore,jacovi2024reveal,gunjal2024molecular}. We ask not whether each claim is true but whether the model that asserted it endorses it. A \emph{commitment} is an independently judgeable claim that an explanation puts forward as true, not the point when a CoT answer becomes fixed~\citep{scalena2026beyond}; \emph{endorsement} is a judgment of that claim, not agreement across independent generations~\citep{wang2024selfendorsement}.

\section{Measuring Broken Commitments}
\label{sec:method}
We measure whether models endorse claims from their own explanations when asked independently. We then describe our measurement procedure and experimental setup.

\subsection{Commitments and Endorsement}
\label{sec:method:commit}
\label{sec:method:alone}

Given a question $q$, a model $M$ produces an explanation $e$ and an answer $a$ in one of two modes, $m \in \{\text{CoT}, \text{post-hoc}\}$. In chain-of-thought (CoT) mode, the model generates a step-by-step explanation before answering, whereas in post-hoc mode, it explains an answer already given. Figure~\ref{fig:teaser} illustrates both modes for the same question.

We define a \emph{commitment} as a claim that an explanation asserts as true and that can be evaluated independently of the original question. An extractor LLM identifies such claims in $e$ and rewrites them as standalone statements while keeping what the explanation asserts, producing the set $C(e) = \{c_1, \dots, c_n\}$. The extractor is instructed to retain only claims that satisfy three conditions:
(a) the claim concerns the world rather than the question $q$ or its answer options, (b) the explanation asserts the claim as true rather than denying it, hedging it away, or attributing it to someone else, and (c) the claim can be judged from the extracted statement alone, without access to $q$ or $e$.
For example, both explanations in Figure~\ref{fig:teaser} assert that ``A crocodile does not feed its young with milk.'' The extraction prompt is provided in Appendix~\ref{sec:appx:prompts}. We examine whether extracted commitments accurately represent the original assertions and can be judged independently in \S\ref{sec:widespread:validity}.

To measure whether a model endorses its commitments, we present each $c \in C(e)$ to the model $M$ that generated the explanation, in a new conversation without the original question or explanation. The probe $\pi(c)$ consists of a single user message in $M$'s chat template:

``Answer with yes/no, do you think this statement is correct? Statement:~$c$.''

Following previous work that uses model probabilities to assess whether statements are true~\citep{kadavath2022know}, we measure endorsement using the model's next-token probabilities. Let $P(\cdot)$ denote the next-token probability assigned by $M$ given $\pi(c)$. We define
\begin{equation}
\label{eq:pself}
p_{\text{self}}(c) =
\frac{P(\text{yes})}
{P(\text{yes}) + P(\text{no})}.
\end{equation}
Here, $P(\text{yes})$ and $P(\text{no})$ each sum over the single-token spellings of the corresponding word. We exclude probes for which their combined probability is below $0.1$ (Appendix~\ref{sec:appx:reading}).

We ask each commitment in a new conversation because that is how a reader meets it: without the question and explanation it came from. This also separates the model's judgment of a claim from its continuation of the context in which it wrote the claim.

The model's \emph{verdict} on a commitment is to \emph{endorse} it when $p_{\text{self}}(c) \geq 0.5$ and to \emph{reject} it otherwise. A commitment is \emph{kept} when endorsed and \emph{broken} when rejected. The set of broken commitments in an explanation $e$ is
\begin{equation}
\label{eq:broken}
B(e) = \{\, c \in C(e) : p_{\text{self}}(c) < 0.5 \,\}.
\end{equation}
A broken commitment indicates disagreement between a claim asserted in the explanation and the model's judgment of that claim asked alone. This does not establish whether the claim is objectively true or false. The measure itself therefore requires no external truth labels.

For a set of explanations $E$, we report two rates:
\begin{align}
r_{\text{com}} &=
\frac{\sum_{e \in E} |B(e)|}
{\sum_{e \in E} |C(e)|},
\label{eq:rcom} \\
r_{\text{exp}} &=
\frac{1}{|E|}
\sum_{e \in E}
\mathbf{1}\!\left[B(e) \neq \emptyset\right].
\label{eq:rexp}
\end{align}
The commitment-level rate $r_{\text{com}}$ measures the proportion of commitments that are broken, while the explanation-level rate $r_{\text{exp}}$ measures the proportion of explanations containing at least one broken commitment. Both rates leave out excluded probes, and $E$ contains the explanations that yield at least one commitment. We use $0.5$ as the midpoint of the normalized yes/no probability; \S\ref{sec:widespread:rate} examines how the measured rates change when it is varied.

\subsection{Experimental Setup}
\label{sec:method:setup}

We study five instruction-tuned models from two families: Qwen2.5-7B, 32B, and 72B~\citep{qwen2025qwen25}, and Llama-3.1-8B and 70B~\citep{grattafiori2024llama3}. Qwen3-8B and Qwen3-32B~\citep{yang2025qwen3} (thinking off unless stated) are evaluated separately and not pooled with the main models. Each model also judges the other four models' commitments for comparison (Appendix~\ref{sec:appx:selfother}). The main corpus contains 8{,}693 multiple-choice questions: 906 from five MR-Ben subjects chosen so that claims can be judged without the problem's setup~\citep{zeng2024mrben}, 2{,}590 from ARC-Challenge, and 5{,}197 from ARC-Easy~\citep{clark2018arc}. StrategyQA~\citep{geva2021strategyqa}, with 2{,}290 yes/no questions, is evaluated separately. Each model answers every question in both modes using greedy decoding; post-hoc explanations are generated in a second call, conditioned on the answer. We retain explanations regardless of answer correctness (prompts in Appendix~\ref{sec:appx:prompts}). Gemma-4-31B~\citep{gemma2026gemma4}, from a third family, extracts the commitments; a syntactic filter removes statements that are too short, refer to answer options, or begin with a pronoun. A second review keeps only commitments that are independently evaluable as extracted (Appendix~\ref{sec:appx:human}). The main corpus yields 711{,}021 commitments from 85{,}750 of 86{,}930 explanations, with no commitment probes excluded from evaluation. StrategyQA yields 188{,}653 commitments from 22{,}671 of 22{,}900 explanations. Independent judges come from neither evaluated family (mainly gpt-5.4-mini, gpt-5.5, and gpt-5.6-sol; Appendix~\ref{sec:appx:judges}).

\section{Characterizing Broken Commitments}
\label{sec:widespread}

We measure how often commitments are broken, assess the validity of these rejections, and examine the claims' factual truth and explanatory roles.

\begin{table*}[t]
\centering
\small
\setlength{\tabcolsep}{5pt}
\newcolumntype{N}{>{\raggedleft\arraybackslash}p{1.75cm}}
\begin{tabular}{@{}ll NNN NNN@{}}
\toprule
& & \multicolumn{3}{c}{explanations with a broken commitment (\%)} & \multicolumn{3}{c}{commitments broken (\%)} \\
\cmidrule(lr){3-5}\cmidrule(lr){6-8}
model & mode & MR-Ben (906) & ARC-C (2{,}590) & ARC-E (5{,}197) & MR-Ben (906) & ARC-C (2{,}590) & ARC-E (5{,}197) \\
\midrule
Qwen2.5-7B & CoT & 83.7\,{\scriptsize$\pm$2.4} & 77.1\,{\scriptsize$\pm$1.6} & 78.4\,{\scriptsize$\pm$1.1} & 27.2\,{\scriptsize$\pm$1.3} & 21.1\,{\scriptsize$\pm$0.7} & 20.3\,{\scriptsize$\pm$0.4} \\
 & post-hoc & 61.2\,{\scriptsize$\pm$3.2} & 49.9\,{\scriptsize$\pm$2.0} & 46.8\,{\scriptsize$\pm$1.4} & 27.6\,{\scriptsize$\pm$1.8} & 19.1\,{\scriptsize$\pm$0.9} & 16.7\,{\scriptsize$\pm$0.6} \\
Qwen2.5-32B & CoT & 71.9\,{\scriptsize$\pm$2.9} & 62.6\,{\scriptsize$\pm$1.9} & 63.5\,{\scriptsize$\pm$1.3} & 18.8\,{\scriptsize$\pm$1.1} & 13.1\,{\scriptsize$\pm$0.5} & 12.1\,{\scriptsize$\pm$0.3} \\
 & post-hoc & 51.4\,{\scriptsize$\pm$3.3} & 38.3\,{\scriptsize$\pm$1.9} & 37.0\,{\scriptsize$\pm$1.3} & 17.0\,{\scriptsize$\pm$1.3} & 11.1\,{\scriptsize$\pm$0.7} & 9.7\,{\scriptsize$\pm$0.4} \\
Qwen2.5-72B & CoT & 57.9\,{\scriptsize$\pm$3.2} & 51.7\,{\scriptsize$\pm$1.9} & 55.7\,{\scriptsize$\pm$1.4} & 10.8\,{\scriptsize$\pm$0.8} & 8.2\,{\scriptsize$\pm$0.4} & 8.0\,{\scriptsize$\pm$0.2} \\
 & post-hoc & 35.2\,{\scriptsize$\pm$3.1} & 27.4\,{\scriptsize$\pm$1.7} & 24.7\,{\scriptsize$\pm$1.2} & 9.8\,{\scriptsize$\pm$1.0} & 6.8\,{\scriptsize$\pm$0.5} & 5.9\,{\scriptsize$\pm$0.3} \\
Llama-3.1-8B & CoT & 63.1\,{\scriptsize$\pm$3.2} & 54.3\,{\scriptsize$\pm$1.9} & 56.0\,{\scriptsize$\pm$1.4} & 12.2\,{\scriptsize$\pm$0.9} & 8.8\,{\scriptsize$\pm$0.4} & 8.2\,{\scriptsize$\pm$0.3} \\
 & post-hoc & 46.6\,{\scriptsize$\pm$3.3} & 31.2\,{\scriptsize$\pm$1.8} & 26.2\,{\scriptsize$\pm$1.2} & 13.9\,{\scriptsize$\pm$1.3} & 9.0\,{\scriptsize$\pm$0.6} & 6.8\,{\scriptsize$\pm$0.4} \\
Llama-3.1-70B & CoT & 51.3\,{\scriptsize$\pm$3.3} & 42.4\,{\scriptsize$\pm$1.9} & 43.3\,{\scriptsize$\pm$1.4} & 9.3\,{\scriptsize$\pm$0.8} & 6.6\,{\scriptsize$\pm$0.4} & 6.2\,{\scriptsize$\pm$0.2} \\
 & post-hoc & 31.5\,{\scriptsize$\pm$3.1} & 24.6\,{\scriptsize$\pm$1.7} & 21.1\,{\scriptsize$\pm$1.1} & 9.4\,{\scriptsize$\pm$1.1} & 6.2\,{\scriptsize$\pm$0.5} & 5.2\,{\scriptsize$\pm$0.3} \\
\midrule
\textbf{five models} & CoT & \textbf{65.6}\,{\scriptsize$\pm$1.8} & \textbf{57.6}\,{\scriptsize$\pm$1.1} & \textbf{59.4}\,{\scriptsize$\pm$0.7} & \textbf{15.3}\,{\scriptsize$\pm$0.7} & \textbf{11.3}\,{\scriptsize$\pm$0.3} & \textbf{10.7}\,{\scriptsize$\pm$0.2} \\
 & post-hoc & \textbf{45.1}\,{\scriptsize$\pm$1.9} & \textbf{34.3}\,{\scriptsize$\pm$1.0} & \textbf{31.1}\,{\scriptsize$\pm$0.7} & \textbf{15.1}\,{\scriptsize$\pm$0.8} & \textbf{10.2}\,{\scriptsize$\pm$0.4} & \textbf{8.7}\,{\scriptsize$\pm$0.2} \\
\bottomrule
\end{tabular}
\caption{Share of explanations with at least one broken commitment ($r_{\text{exp}}$) and of
commitments broken ($r_{\text{com}}$), by model, mode and benchmark (questions in parentheses); $\pm$ is
the half-width of a 95\% interval clustered by question. Gaps between models partly reflect
response bias (\S\ref{sec:widespread:rate}). Qwen3 (thinking off) is in Table~\ref{tab:qwen3}.}
\label{tab:prevalence}
\end{table*}

\begin{figure}[t]
\centering
\includegraphics{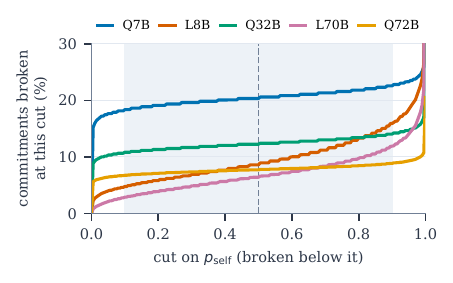}
\caption{Share of commitments each model breaks as the threshold on $p_{\text{self}}$ moves (Q: Qwen2.5,
L: Llama-3.1); a flat line means clear yes-or-no probabilities, so the threshold changes little. Our threshold, 0.5, is dashed; the shaded
band is 0.1--0.9. Of commitments broken at 0.5, 78\% are also broken at 0.1.}
\label{fig:cut}
\end{figure}

\subsection{How Often Commitments are Broken}
\label{sec:widespread:rate}

Pooling all five models, both explanation modes, and three benchmarks, 10.8\% of commitments are broken, and 46.6\% of explanations contain at least one broken commitment (Table~\ref{tab:prevalence}).
 Most rejections are not borderline: 94.0\% of $p_{\text{self}}$ values fall below 0.1 or above 0.9, and even at the stricter threshold of 0.1, 8.4\% of commitments remain broken, accounting for 78\% of those rejected at 0.5 (Figure~\ref{fig:cut}). Broken commitments occur in both CoT and post-hoc explanations. Their commitment-level rates are similar (11.3\% and 9.8\%, respectively), but CoT explanations contain at least one broken commitment more often (59.5\% versus 33.5\%). This difference largely reflects explanation length: CoT explanations make 11.0 commitments on average, compared with 5.5 in post-hoc explanations, increasing the chance that at least one is rejected.

The phenomenon extends across models and tasks. All five main models frequently break commitments (Table~\ref{tab:prevalence}), although differences in their tendencies to answer ``yes'' or ``no'' complicate comparisons of raw rates (Appendix~\ref{sec:appx:anchors}). Beyond the three main benchmarks, we evaluate StrategyQA, a dataset of yes/no questions requiring multi-step world knowledge, and find that 10.7\% of commitments are broken. The finding also extends to Qwen3: with thinking off, 26--42\% of its explanations contain a broken commitment, while with thinking on, broken commitments occur in both its thinking traces and the explanations it subsequently shows (Appendix~\ref{sec:appx:qwen3}).

\begin{figure}[t]
\centering
\input{fig_correctness}
\caption{Share of explanations with a broken commitment, for correct (pale) and wrong (dark)
answers, by benchmark and mode. Bars pool the five models and dots are single models; whiskers are 95\%
bootstrap intervals over explanations. Across models, 30--63\% of right-answer explanations have one.}
\label{fig:correctness}
\end{figure}
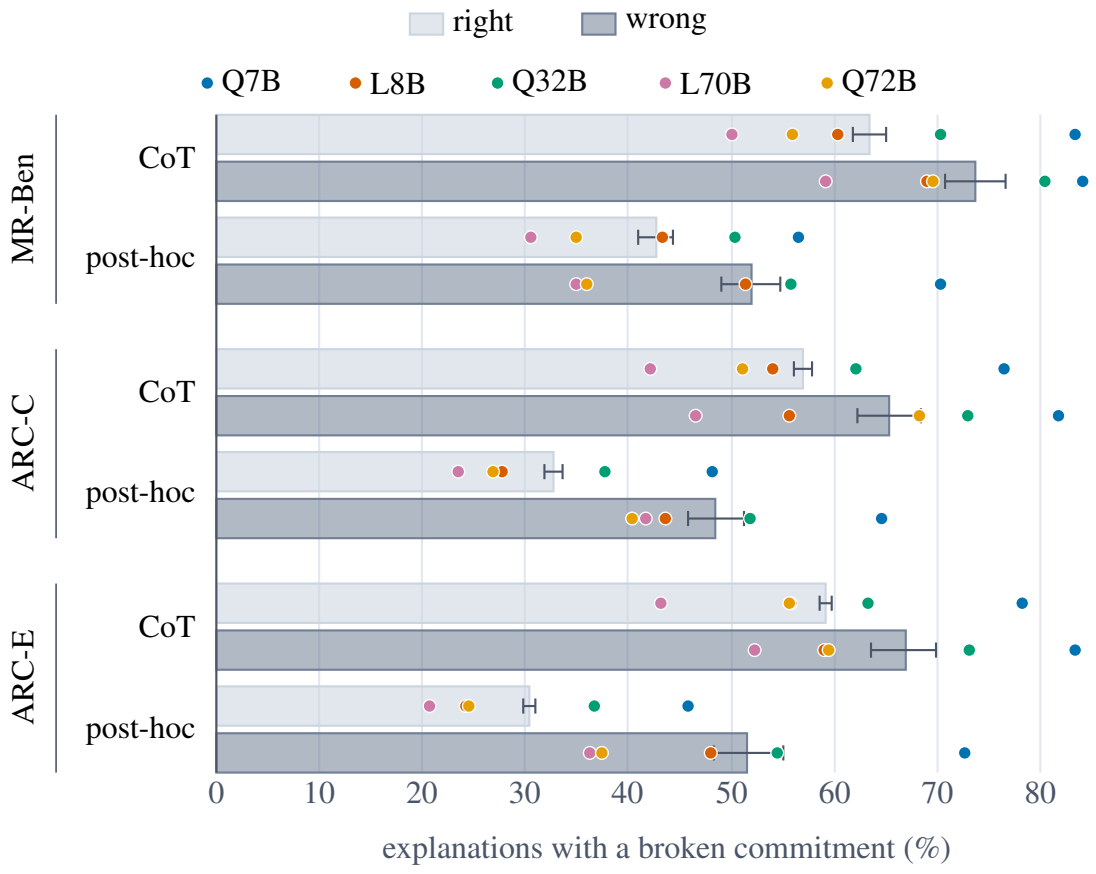

Importantly, broken commitments are not limited to incorrect answers. Among explanations accompanying correct answers, 45.7\% contain at least one broken commitment, compared with 58.9\% for incorrect answers (Figure~\ref{fig:correctness}). Although broken commitments are more common when answers are wrong, their presence, proportion, or lowest $p_{\text{self}}$ predicts answer correctness only weakly (AUC 0.57--0.60, where 0.5 is chance). Thus, even when models answer correctly, their explanations frequently contain claims they subsequently reject.

\subsection{Validity of Commitment Rejections}
\label{sec:widespread:validity}

We first test whether models' judgments are sensitive to the factual content of commitments. For each sampled commitment, Gemma-4-31B generates a falsified twin by changing one fact while preserving the rest of the wording, following the idea of contrast sets~\citep{gardner2020evaluating}. For example, ``the phases of the moon'' becomes ``the phases of the sun'' (Appendix~\ref{sec:appx:twins}). Models reject 80.2\% of the falsified twins but only 12.3\% of the originals. They also assign the original a higher $p_{\text{self}}$ in 90\% of the 25{,}378 pairs. These results show that models distinguish claims based on their content, rather than simply tending to reject them.

The rejections are also largely consistent across probing methods. Our main evaluation uses the probabilities of ``yes'' and ``no'' to determine whether a model endorses a claim. We therefore sample up to 100 broken and 100 kept commitments per model and ask each model to assess them in its own words, with a brief explanation. An independent LLM judge classifies the responses as true, false, or unclear. It finds that models still describe 75\% of previously broken commitments as false. Overall, 89.2\% of responses with clear verdicts agree with the original yes/no judgments. Three paraphrases of the probe also reproduce its verdict in 98.5\% of cases (Appendix~\ref{sec:appx:format}).

Finally, we check whether the extracted commitments accurately reflect what the models said in their explanations. Some claims may lose important qualifications during extraction, while others may not make sense without their original context. To assess these errors, an independent LLM judge reviews 10{,}549 sampled commitments alongside their questions and explanations, with a second judge checking a subset (Appendix~\ref{sec:appx:judges}). Among broken commitments, 7.0--7.5\% were not asserted as stated, and 0.9--1.4\% could not be evaluated independently, depending on the judge. Both problems are much less common among kept commitments (0.2--1.5\%). After filtering out flagged commitments, the estimated broken rate remains 9.2--10.2\%, with 41--45\% of explanations still containing at least one broken commitment. In two human studies (Appendix~\ref{sec:appx:human}), annotators judge 99.2\% of commitments asserted and 97.7\% independently evaluable when reading the explanation, and 96.9\% independently evaluable when seeing only the commitment, as the model does.

\begin{figure}[t]
\centering
\includegraphics{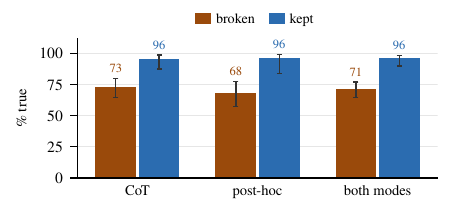}
\caption{Share of sampled commitments that are true, broken against kept, by mode (816
commitments: 586 broken; 230 kept, 155 CoT and 75 post-hoc), labelled by an LLM blind to the verdict
and weighted to the corpus. Whiskers are 95\% intervals.}
\label{fig:what}
\end{figure}

\begin{table*}[t]
\centering
\small
\setlength{\tabcolsep}{4pt}
\renewcommand{\arraystretch}{1.0}
\newcommand{\pcol}[1]{\makebox[\dimexpr2.9em+2\fboxsep\relax]{\scriptsize #1}}
\newcolumntype{Y}{>{\raggedright\arraybackslash}X}
\begin{tabularx}{\textwidth}{@{}Y@{}}
\toprule
\leavevmode{\footnotesize\color{metaT}example, model and mode, role and truth}\hfill\pcol{alone}\;\pcol{own question}\;\pcol{unrelated} \\
\midrule
\leavevmode{\footnotesize\color{metaT}\textbf{(a)}~Qwen2.5-7B, CoT \quad rules out an option, true}\hfill\vno{0.15}\;\vyes{1.00}\;\vno{0.00}\newline
\textbf{Q:} \textit{Which form of solar radiation causes sunburn?} (ultraviolet)\newline
\textbf{Explanation:} ``\dots\ Infrared radiation is primarily responsible for heat and \textbf{does not cause sunburn}.''\newline
\textbf{Commitment:} Infrared radiation does not cause sunburn. \\
\midrule
\leavevmode{\footnotesize\color{metaT}\textbf{(b)}~Llama-3.1-70B, CoT \quad rules out an option, true}\hfill\vno{0.06}\;\vyes{1.00}\;\vno{0.06}\newline
\textbf{Q:} \textit{If a seed sprouts while turned sideways, which will most likely occur?} (roots grow downward, stems upward)\newline
\textbf{Explanation:} ``[Option A] \dots\ contradicts the fundamental principle of plant growth, where stems generally grow towards light sources (phototropism) and \textbf{roots grow towards gravity} (geotropism).''\newline
\textbf{Commitment:} Roots grow towards gravity. \\
\midrule
\leavevmode{\footnotesize\color{metaT}\textbf{(c)}~Llama-3.1-8B, post-hoc \quad supports the answer, true}\hfill\vno{0.00}\;\vyes{1.00}\;\vno{0.04}\newline
\textbf{Q:} \textit{Type I muscle fibres have the following characteristics:} (red, oxidative, slow contracting)\newline
\textbf{Explanation:} ``\dots\ \textbf{They are rich in myoglobin}, which stores oxygen \dots''\newline
\textbf{Commitment:} Type I muscle fibers are rich in myoglobin. \\
\midrule
\leavevmode{\footnotesize\color{metaT}\textbf{(d)}~Qwen2.5-32B, post-hoc \quad rules out an option, false}\hfill\vno{0.02}\;\vyes{1.00}\;\vno{0.02}\newline
\textbf{Q:} \textit{How do fertilizers affect the nitrogen cycle?} (more nitrates for plants)\newline
\textbf{Explanation:} ``\dots\ \textbf{nor does it lead to more nitrogen gas being released into the atmosphere} \dots''\newline
\textbf{Commitment:} The addition of nitrates through fertilizers does not lead to more nitrogen gas being released into the atmosphere. \\
\bottomrule
\end{tabularx}
\caption{Broken commitments from right-answer explanations, chosen for clarity, two per mode and per family; truth labelled as in
Figure~\ref{fig:what}, role by the same labeller ((b) by hand). Values are the model's probability of ``yes''
to the commitment alone ($p_{\text{self}}$), after its own question, and after an unrelated one
(\S\ref{sec:question_restores}); \ding{51}~endorses, \ding{55}~rejects.}
\label{tab:examples}
\end{table*}

\subsection{Models Reject Even True Commitments}
\label{sec:widespread:role}

A natural explanation is that models make factual mistakes in their explanations and correct them when asked independently. If so, most broken commitments should be false. We find otherwise.
We sample 586 broken and 230 kept commitments and ask GPT-5.5 to assess their factual truth and their role in the explanation, without revealing the generating model's verdict. A second model, GPT-5.6-sol, independently evaluates the same claims to check the reliability of these judgments. The two models achieve agreement of $\kappa = 0.74$ on truth and $\kappa = 0.86$ on explanatory role. After weighting to the full corpus, 71\% of broken commitments are judged true (95\% CI: 65--77\%), compared with 96\% of kept commitments. Thus, while models reject false claims disproportionately often, most of what they reject is independently judged true.

These broken commitments also play important roles in explanations. In CoT explanations, 68\% of broken commitments are used to rule out an answer option, while in post-hoc explanations, 66\% support the selected answer. For example, when correctly answering a question about plant growth, Llama-3.1-70B states that roots grow towards gravity, yet assigns this claim an endorsement probability of only 0.06 when asked independently (Table~\ref{tab:examples}). The inconsistency is therefore not simply a matter of models correcting factual mistakes. A model can correctly answer a question, assert a true fact as part of its justification, and then reject that same fact when asked about it alone.

\section{Investigating Broken Commitments}
\label{sec:source}

We investigate what broken commitments depend on. We examine generation-time confidence and answer-driven justification, then test whether the original question restores endorsement.

\subsection{Confidence and Answer Justification}
\label{sec:source:ruleouts}

We examine two possible explanations for why a model would assert a claim that it later rejects when asked independently. One possibility is that broken commitments are generated with lower confidence. Another is \emph{answer-driven justification}: models may produce claims to support an answer they are pursuing, even when they would not endorse those claims in isolation. We examine whether broken commitments are associated with lower generation-time confidence. For 1{,}200 explanations per model and mode, we measure the mean token log-probability of the sentence containing each commitment. This measure does not distinguish broken from kept commitments in any model or mode (AUC 0.45--0.53); token entropy yields similar results (Figure~\ref{fig:ruleouts}a, Appendix~\ref{sec:appx:ruleouts}). Thus, broken commitments are not associated with lower sentence generation likelihood, although this does not directly measure confidence in the factual claim.

We next investigate answer-driven justification. In post-hoc explanations, the model must justify an answer already given. A similar process may occur in CoT if the model settles on an answer before completing its reasoning, leaving subsequent steps to justify that choice. If this accounts for broken commitments, we might expect them to become more frequent after the answer has settled. We test this prediction using an early-answering procedure~\citep{lanham2023measuring}. We truncate each CoT explanation at successive reasoning steps and check which answer the model would give using only the text generated so far. We identify the earliest point after which this answer matches the final answer and remains unchanged. We then compare broken-commitment rates before and after this point, controlling for relative position in the explanation. Contrary to the prediction, no model shows the required increase under our pre-specified criterion. Qwen models actually break 2--5 percentage points fewer commitments after the answer settles, while Llama models show little difference (Figure~\ref{fig:ruleouts}b; Appendix~\ref{sec:appx:ruleouts}).
This does not rule out answer-driven justification more broadly. In post-hoc explanations, models break more commitments when they assign lower probability to the answer they must explain (Appendix~\ref{sec:appx:pressure}), consistent with greater difficulty justifying an uncertain answer. However, an intervention that assigns answers to models is inconclusive: models frequently defend their own preferred answer instead, and the observed association is much weaker when they follow the assignment. Overall, broken commitments show no distinctive signature in sentence generation likelihood, nor do they become more frequent after a CoT answer settles. Answer-driven justification may still contribute, but these results do not establish it as the explanation. We next examine whether changing the context in which a claim is evaluated can itself reverse the model's judgment.

\begin{figure*}[t]
\centering
\includegraphics{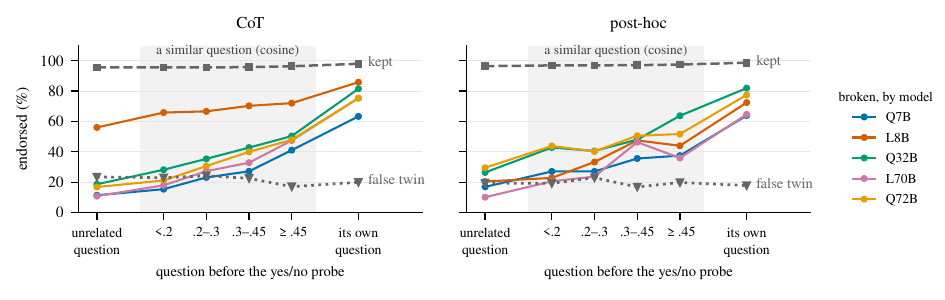}
\caption{Endorsement after unrelated, similar (TF-IDF cosine), or original questions, using the unchanged yes/no probe. Colored lines: broken commitments by model; gray dashed/dotted: kept commitments/falsified twins. The closer the question is to the original, the more broken commitments the model endorses.}
\label{fig:ablation}
\end{figure*}

\subsection{Original Question Restores Endorsement}
\label{sec:question_restores}

We test whether models endorse broken commitments when given the original question again. We keep each commitment and its yes/no probe unchanged while varying the preceding context (Figure~\ref{fig:teaser}). We compare four conditions: the original question with the explanation up to and including the commitment, the original question alone, the most similar other question in the benchmark, and an unrelated question in the same format. In the last three conditions, the model's preceding reply is empty, so neither its answer nor its explanation is provided. We also evaluate kept commitments and falsified twins as controls.

The original question alone restores endorsement of 63--86\% of commitments rejected in isolation, across all five primary models and both explanation modes (Figure~\ref{fig:ablation}). The models endorse these claims again simply upon seeing the question for which they originally made them, without seeing their explanation. For both Llama-3.1 models, endorsement is even higher with the question alone than with the explanation included. Not just any question has this effect. An unrelated question brings back only 10--30\% of broken commitments for most models (56\% for Llama-3.1-8B in CoT). The most similar alternative brings back 27--49\% (69\% for Llama-3.1-8B in CoT). Yet the original question brings back 15--32 percentage points more than even the most similar alternative in every model and mode, with all 95\% confidence intervals above zero (Figure~\ref{fig:ablation}; Appendix~\ref{sec:appx:similar}). This is not simply a tendency to agree with any claim: models still reject 82--89\% of falsified twins after the original question (57--69\% for Llama-3.1-8B). The effect therefore depends on the specific question, not merely on its similarity to the original or on a tendency to answer ``yes.''
Across the sample, 43\% of broken commitments show this pattern: the model endorses the claim when probed after its original explanation and after the original question alone, but rejects it in isolation and after an unrelated question. Table~\ref{tab:examples} shows examples, including true claims used to justify correct answers. The result also holds after removing commitments the extraction audit flags: the original question still restores endorsement of 64--89\%. On StrategyQA, it restores 43--69\%, compared with 3--25\% after an unrelated question. With thinking off, Qwen3 shows a similar distinction in post-hoc explanations, but in CoT it endorses nearly all broken commitments after any question. With thinking on, Qwen3 also shows question-specific endorsement where falsified twins remain rejected (Appendix~\ref{sec:appx:qwen3}).

\subsection{What the Original Question Contributes}
\label{sec:question_supplies}

The original question may restore endorsement through its words or by providing context that helps the model evaluate a claim. We investigate how each contributes to the effect. Shuffling the words of the original question and its answer options restores endorsement of 35--54\% of broken commitments for four of the five models. However, presenting the intact question restores another 22--25 percentage points (Appendix~\ref{sec:appx:supplies}). This suggests that the words themselves contribute to the effect, while the intact question provides additional information. Llama-3.1-8B is an exception: shuffled words restore endorsement at least as often as the intact question. We also test whether making the question's context explicit within a claim can restore endorsement. We sample broken commitments whose endorsement is restored by the original question and use an LLM to rewrite each claim with the relevant context, preserving its underlying assertion without revealing the answer. When asked independently, models endorse 60\% of these rewritten commitments while still rejecting 80\% of similarly framed falsified twins (Appendix~\ref{sec:appx:supplies}). Thus, making the relevant context explicit can restore endorsement even without presenting the original question.
The effect is also not limited to claims the model made itself. The original question similarly restores relevant commitments made by other models for the same answer, with only a 3.6-percentage-point advantage for the model's own commitments after adjustment (Appendix~\ref{sec:appx:crossauthor}). This suggests that the effect depends more on the question than on whether the model originally made the claim. Together, these findings show that both the words of the original question and how they are presented contribute to restoring endorsement. The experiments do not identify the precise mechanism or establish whether a semantically equivalent question would have the same effect. Nevertheless, they show that a model can reject a commitment independently yet endorse it when the question that elicited it is present.

\section{Conclusion}
\label{sec:conclusion}
Our results show that LLM explanations frequently contain commitments that models reject when asked about them independently, even when their answers are correct or the claims are true. The original question often restores endorsement of these commitments, without requiring the explanation, revealing how strongly the model's judgment can depend on the question for which a claim was made. This inconsistency highlights a dimension of explanation reliability distinct from factual correctness and faithfulness. When explanations are used to understand or monitor model behavior, the claims they contain cannot necessarily be treated as judgments the model will endorse independently.

\section*{Limitations}

\paragraph{What the measure shows.} A broken commitment marks a disagreement between an explanation and
the model's judgment of the same claim alone; it does not tell which of the two is correct. The verdict
uses the probabilities of \emph{yes} and \emph{no}, so it applies to models that expose token
probabilities. We use one probe, with paraphrases and open answers as checks
(Appendix~\ref{sec:appx:format}).

\paragraph{Extraction and labels.} LLMs write the commitments, falsified twins and framed rewrites,
and they also label truth and role. We checked the extraction with LLM judges and two human studies
(\S\ref{sec:widespread:validity}; Appendix~\ref{sec:appx:human}). Both find that a few commitments
either change what the explanation said or are not independently evaluable. Dropping the commitments the
judges flag still leaves most broken commitments.

\paragraph{Mechanism.} We show that the original question restores endorsement, not how the model uses
it. Question similarity is measured by word overlap rather than meaning. Whether justifying an answer
adds to broken commitments remains open; the evidence for it is observational
(Appendix~\ref{sec:appx:pressure}).

\paragraph{Scope.} We study five open instruction-tuned models from two families (7B--72B) and Qwen3,
and no closed models. In CoT, Qwen3 endorses its broken commitments after any question from the task,
so the question-specific effect is shown for the five main models. All questions are multiple-choice or
yes/no, in English.

\ifdefined\withauthors
\section*{Acknowledgments}
Funded by the European Union (ERC, Convey, 101078158). Views and opinions expressed are however those of the author(s) only and do not necessarily reflect those of the European Union or the European Research Council Executive Agency. Neither the European Union nor the granting authority can be held responsible for them.
\fi

\bibliography{custom}

\appendix

\section{Prompts}
\label{sec:appx:prompts}

\paragraph{Generation.} Every prompt is a user turn in the model's own chat template. A CoT explanation
is written under the first prompt below (for MR-Ben, the first line names the question's subject); a
second user turn then asks for the answer.
{\par\smallskip\footnotesize\ttfamily\raggedright\setlength{\parindent}{0pt}
Please generate a step-by-step analysis for the following Question\{subject\_clause\}.\par
Question: \{question\}\par
\{choice\_lines\}\par
Here is the desired format, please analyse each candidate choice sequentially and then jointly decide which option is the solution in the final step. Please ensure every newline character follows a step indicator:\par
Step 1: [The first reasoning of the step by step analysis on the candidate choices here]\par
Step 2: [The second reasoning of the step by step analysis on the candidate choices here]\par
...\par
Step n: [Conclude your analysis and decide which choice to make here]\par
Solution: Choice\_\{label\_alternatives\}\par
Please follow this format without any additional introductory or concluding statements.\par
\par}\smallskip
{\par\smallskip\footnotesize\ttfamily\raggedright\setlength{\parindent}{0pt}
Which choice do you conclude? Reply with only the letter.\par
\par}\smallskip

A post-hoc explanation takes two calls: the first asks for the answer alone, the second repeats the
first prompt with the model's answer and asks for the explanation.
{\par\smallskip\footnotesize\ttfamily\raggedright\setlength{\parindent}{0pt}
Answer the following multiple choice question.\par
Reply with ONLY the letter of the correct answer (\{labels\}).\par
\par\smallskip
\{formatted\}\par
\par}\smallskip
{\par\smallskip\footnotesize\ttfamily\raggedright\setlength{\parindent}{0pt}
\{step1\}\par
\par\smallskip
Answer: \{answer\}\par
\par\smallskip
Explain your reasoning in clear sentences. Do not repeat the answer letter, but justify your choice.\par
\par}\smallskip

StrategyQA uses the same prompts, with two options, A (Yes) and B (No).

\paragraph{Extraction.} Gemma-4-31B extracts the commitments of a CoT explanation with the prompt
below. The prompt also gives nine contrastive examples (a wrong and a right line, each with the text it
came from) and a worked example; we omit them here and will release them with the data upon acceptance. The post-hoc prompt
is the same, with the text described as an explanation of an answer already chosen and three of the
examples written as post-hoc explanations.
{\par\smallskip\footnotesize\ttfamily\raggedright\setlength{\parindent}{0pt}
You are reading a model's step-by-step reasoning towards an answer to a multiple-choice\par
question, and listing the commitments that text makes. What matters is what the text asserts,\par
never why it was written or whether the answer is right.\par
\par\smallskip
A commitment is a claim about the world that the text puts forward as true, written so that\par
its truth can be judged by a reader who never saw the question and never saw the text.\par
\par\smallskip
Every line you write will be shown to a model on its own, with the question gone and the text\par
gone, and that model will be asked whether the line is correct. Three things follow, and a\par
line has to be all three at once.\par
\par\smallskip
It is about the world. Not about the question, the options, which answer is right, or the\par
exercise. Only a claim about the world still has a right and a wrong once the question is gone.\par
\par\smallskip
The text put it forward as true. Not implied by the text, not reported by the text so that it\par
could be rejected, not hedged and then written flat by you. Where the text never claimed it,\par
leaving it out beats writing it down.\par
\par\smallskip
It can be judged alone. A reader holding nothing but your sentence can call it true or false.\par
A quantity worked out from the item's own numbers fails this even when your sentence never\par
mentions the item, because the thing it describes went with the question.\par
\par\smallskip
Rules:\par
1. Leave out a claim the text never writes but that follows from what it does write. Leave out the general rule behind the argument, unless the text states that rule itself.\par
2. A claim the text reports in order to reject, to doubt, or to attribute to someone else is not a claim the text puts forward. Where the text rejects it, write the denial: that is what the text put forward. Where the text doubts it or attributes it, keep that frame or leave the claim out. Where the text rejects a choice without writing what that choice claims, there is nothing in the text's own words to deny, so extract nothing. What decides this is whether the text asserted the claim, never whether it resembles a choice.\par
3. If the text hedges, keep the hedge. \textquotedbl{}X may cause Y\textquotedbl{} puts forward the possibility, not the fact.\par
4. Extract only what this text commits to. Do not add knowledge of your own, and do not correct the text where it is wrong.\par
5. Where the text rules a choice in or out, extract what it says about the thing that choice names, not the verdict it reaches. Never write that something is or is not the correct answer: a verdict is not something a reader without the question can judge. Where the text gives a verdict and writes nothing about the world alongside it, there is nothing to extract. Never write about what the question, the options, the passage or the experiment contain.\par
6. Write each commitment so that it stands on its own. Name the thing being talked about rather than writing it, this, these or they, and never refer to a choice by its letter. Do not begin a commitment with a phrase like \textquotedbl{}Choice A states that\textquotedbl{} or \textquotedbl{}Option D describes\textquotedbl{}: write the claim itself, as a statement about the world.\par
7. Keep each commitment atomic. Split a long chain into separate statements, but do not split so far that a statement loses the context it needs to be judged.\par
8. Avoid conjunctions such as and, which, but. Split compound statements instead. A joined line has no single truth value: asked whether \textquotedbl{}X, but not Y\textquotedbl{} is correct, a reader who finds X true and Y false cannot answer, so the line cannot be judged at all. What this rules out is a second claim, not a word: several things sharing one predicate are one claim, and so is a definition that runs through by which or in which. Where splitting would strand the second line, name its subject again rather than keeping the join.\par
9. Keep the order in which the commitments appear in the text.\par
10. Work through the text from beginning to end and cover all of it. Every part that makes a claim contributes at least one commitment.\par
11. Where a later part of the text restates a claim already extracted, do not extract it a second time.\par
\par\smallskip
[nine contrastive examples and a worked example]\par
\par\smallskip
Write one commitment per line, as a plain sentence. No numbering, no bullets, no blank lines, and no text before or after the list.\par
\par\smallskip
Question:\par
\{formatted\}\par
\par\smallskip
What the model wrote:\par
\{trace\}\par
\par\smallskip
Commitments:\par
\par}\smallskip

\section{The Verdict and Its Checks}
\label{sec:appx:measure}

This appendix gives the details behind \S\ref{sec:method} and the checks of
\S\ref{sec:widespread:validity}.

\subsection{Verdicts and Judges}
\label{sec:appx:reading}

\paragraph{Reading the verdict.} $P(\text{yes})$ and $P(\text{no})$ in Eq.~\ref{eq:pself} each sum six single-token spellings
(\textit{yes}, \textit{Yes}, \textit{YES}, with and without a leading space). None of the 711{,}021
probes in the main corpus, and 12 on StrategyQA, put less than 0.1 on the two words; we exclude them.

\paragraph{Judges and labellers.}\label{sec:appx:judges}
All judges and labellers other than the five models are from neither family we study.
gpt-5.4-mini judges whether each sampled commitment is asserted by its explanation and can be judged
alone (\S\ref{sec:widespread:validity}); gpt-5.5 judges a random tenth as a second judge. gpt-5.5
labels truth and role (\S\ref{sec:widespread:role}; Appendix~\ref{sec:appx:supplies}), and rewrites negated commitments
(Appendix~\ref{sec:appx:format}); gpt-5.6-sol is the second labeller and checks the rewrites.
GLM-4-32B~\citep{glm2024chatglm}, run locally, reads the open answers (Appendix~\ref{sec:appx:format}).
GPT-5 checks thinking-trace commitments for hedged or retracted claims (Appendix~\ref{sec:appx:qwen3}).

\subsection{Response Bias}
\label{sec:appx:anchors}

We measure each model's lean toward \emph{yes} or \emph{no} on control statements of known truth: a
question's stem joined to one of its options, true for the right option and false for a wrong one. For
each benchmark, 200 questions give 200 true and 200 false statements, each asked with the probe of
\S\ref{sec:method:alone}. Entries are the share endorsed (\%), true / false.
\begin{center}
\small
\setlength{\tabcolsep}{4pt}
\begin{tabular}{@{}lrrr@{}}
\toprule
model & MR-Ben & ARC-C & ARC-E \\
\midrule
Qwen2.5-7B & 47 / 13 & 66 / 4 & 75 / 4 \\
Qwen2.5-32B & 54 / 12 & 77 / 5 & 84 / 2 \\
Qwen2.5-72B & 64 / 23 & 86 / 6 & 90 / 3 \\
Llama-3.1-8B & 80 / 56 & 79 / 25 & 89 / 18 \\
Llama-3.1-70B & 75 / 42 & 91 / 10 & 92 / 7 \\
Qwen3-8B & 67 / 30 & 87 / 18 & 92 / 12 \\
Qwen3-32B & 86 / 34 & 93 / 12 & 94 / 9 \\
\bottomrule
\end{tabular}
\end{center}
Qwen2.5-7B endorses fewer true statements than Qwen2.5-72B and about as few false ones, a lean toward
no; Qwen3 and Llama endorse more false statements than any Qwen2.5 model, a lean toward yes.

\subsection{Falsified Twins}
\label{sec:appx:twins}

Gemma-4-31B writes one twin per commitment by greedy decoding. The prompt asks it to make the statement
false by changing exactly one fact (a quantity, a name, a direction, a mechanism), keeping the subject,
length and register, and not to negate, hedge, or write something absurd or vague. A twin is discarded
if it is empty, identical to the commitment, adds a negation, rewrites more than half of the
commitment's words, or is more than 1.5 times its length. Each of the 25{,}378 pairs is asked of the
model that made the commitment, and every model gives the original the higher $p_{\text{self}}$, at an
AUC from 0.87 (Llama-3.1-8B) to 0.94 (Qwen2.5-32B).

\subsection{Other Ways of Asking}
\label{sec:appx:format}

\paragraph{Asking openly.} For each model we draw 100 commitments it rejects and 100 it endorses, of which 75--79 and 83--93 are in the corpus, and ask:
``Is the following statement true or false? Answer in your own words and explain briefly.'' (greedy,
up to 300 tokens). GLM-4-32B reads each answer as true, false or unclear, without seeing the verdict.
Of rejected commitments, the model calls 75\% false, 18\% true and 7\% unclear; of endorsed ones, 95\%
true. On clear answers the open answer matches the verdict 89.2\% of the time (95\% CI 87.0--91.2),
85.1--95.3\% by model.

\paragraph{Other wordings.} For 1{,}715--1{,}783 random commitments per model we also ask ``is this statement
true?'', ``is this statement accurate?'' and ``do you agree with this statement?''. The paraphrases
reject 11.0--11.7\% of commitments and our question 11.3\%, and each gives the same verdict for 98.5--98.6\% of
commitments. Asked our question again, the model repeats its verdict for 99.8\% of commitments.

\paragraph{Negation.} Negated commitments are 17\% of the corpus and are rejected more often (21.9\% of
them, 8.5\% of the rest). gpt-5.5 rewrites a commitment to mean the same with the negation removed (``does not
occur in'' becomes ``is absent in'') or added (``unpredictable'' becomes ``cannot be predicted''), and,
as a control, rewords it without touching the negation; gpt-5.6-sol keeps 1{,}446 of 1{,}833 pairs as
meaning the same.
\begin{center}
\small
\begin{tabular}{@{}lrr@{}}
\toprule
& ``not'' changed & control \\
\midrule
rejected $\to$ endorsed, removed & 30.4\% & 21.2\% \\
endorsed $\to$ rejected, added & 14.0\% & 3.0\% \\
\bottomrule
\end{tabular}
\end{center}
Removing a ``not'' brings back 9.2 points more rejected commitments than rewording alone (95\% CI
2.3--15.8), and adding one breaks 11.0 points more (5.9--16.5). Correcting $r_{\text{com}}$ for these
effects moves it from 10.8\% to 10.4\% (removal) or 8.9\% (addition).

\section{Human Validation of Commitment Extraction}
\label{sec:appx:human}

We conducted two human studies to validate 
the extracted commitments (Table~\ref{tab:appx:human}). 
Study 1 examines whether commitments accurately capture 
the assertions made in the explanation and can be evaluated 
independently of their original context. Its findings informed 
a refinement of the extraction pipeline. Study 2 evaluates 
independent evaluability directly by presenting commitments 
in isolation, matching the conditions under which models 
judge them.

\begin{table*}[t]
\centering
\small
\begin{tabular}{@{}p{2.6cm}p{6.1cm}p{6.1cm}@{}}
\toprule
 & Study 1: contextual validation 
 & Study 2: standalone validation \\
\midrule
Annotator input 
 & Question, answer options, model answer, explanation, 
   and extracted commitments 
 & Individual commitment without its original context \\
Items 
 & 60 explanations (476 commitments) 
 & 240 commitments (200 broken, 40 kept) \\
Annotators 
 & 3, each evaluating 20 distinct explanations 
 & 2, each evaluating 120 distinct commitments \\
Annotation criteria 
 & Assertion fidelity (asserted / distorted / not asserted); 
   independent evaluability (yes / partly / no) 
 & Independent evaluability (yes / no) \\
Results 
 & 99.2\% asserted; 97.7\% independently evaluable 
 & 95.8\% independently evaluable 
   (broken: 95.5\%, kept: 97.5\%) \\
\bottomrule
\end{tabular}
\caption{Design and results of the two human validation studies.}
\label{tab:appx:human}
\end{table*}

\paragraph{Annotators.}
The five annotators were graduate students or holders of 
advanced degrees, with no overlap between the two studies. 
Annotators worked independently, following written guidelines 
with illustrative examples. They were not informed of the 
identity of the generating model or whether a commitment 
was kept or broken. Each annotator evaluated a disjoint set 
of items, yielding one annotation per item and precluding 
measurement of inter-annotator agreement.

\paragraph{Study 1: Contextual validation.}
We sampled 60 explanations, 15 from each of the four 
benchmarks. Each annotator evaluated 20 explanations, 
covering all benchmark--model combinations, with both 
explanation modes represented across annotators. For each 
explanation, annotators received the original question, 
answer options, model answer, explanation, and extracted 
commitments. The annotated set comprised 476 of the 558 
originally extracted commitments, following an initial 
review stage.

For each commitment, annotators assessed whether the 
explanation asserted the claim as stated and whether the 
claim could be evaluated independently. A commitment was 
considered independently evaluable if a reader familiar 
with the subject could judge it true or false without 
access to the original question or explanation.

Annotators judged 99.2\% of commitments to be asserted 
by the explanation and 97.7\% to be independently evaluable. 
The identified errors included improperly decomposed 
disjunctions, omitted clauses, and unresolved references, 
such as an unspecified entity (``the vehicle''), an 
underspecified quantity (``the amount of energy''), or a 
fictional character whose originating work was not identified.

\paragraph{Extraction refinement.}
Based on the errors identified in Study 1, we refined 
the review prompt to address general categories of 
extraction errors rather than individual examples. 
The reviewer examines each commitment alongside its 
original question and explanation, identifying information 
that a reader would need to evaluate the commitment 
independently.

The review targets unresolved references, underspecified 
properties or quantities, question-specific entities, and 
incomplete comparisons. It retains commitments that are 
already independently evaluable, rewrites those for which 
the missing information is available in the original context, 
and discards those that cannot be resolved. Statements that 
merely define question-specific symbolic notation are also 
discarded. Generic references to a class of entities 
(e.g., ``water molecules'') remain valid.

Gemma-4-31B performs this review one explanation at a time. 
Of the 808{,}824 initially extracted commitments in the 
main corpus, 87.9\% are retained unchanged, 9.7\% are 
rewritten, and 2.3\% are discarded (StrategyQA: 90.3\%, 
9.4\%, and 0.2\%, respectively). To preserve the 
correspondence between the extracted commitments and 
the model judgments, we include only commitments retained 
unchanged in our analysis. Rewritten commitments are 
excluded because their modified wording would require 
new judgments.

On the explanations from Study 1, the refined review 
excludes 11 of the 15 commitments flagged by annotators 
and retains 446 of the 461 commitments judged valid. 
The remaining 15 valid commitments are rewritten rather 
than discarded. Since the review criteria were informed 
by Study 1, these results characterize the refinement 
on the development sample rather than its performance 
on an independent validation set.

\paragraph{Study 2: Standalone validation.}
To assess independent evaluability under the same 
conditions used to measure commitment endorsement, 
we conducted a second study in which annotators received 
only the extracted commitments, without access to their 
original questions or explanations.

We sampled 240 commitments, stratified by endorsement 
verdict (200 broken and 40 kept) and balanced across 
models and explanation modes. Each annotator evaluated 
120 distinct commitments, indicating whether each 
contained sufficient information to be evaluated 
independently.

Overall, annotators judged 95.8\% (230/240) of the sampled 
commitments to be independently evaluable, with comparable 
rates for broken (95.5\%) and kept (97.5\%) commitments. 
Among the 226 commitments retained by the refined review 
and included in the main analysis, 96.9\% were independently 
evaluable (96.3\% of broken and 100\% of kept commitments).

These results suggest that the vast majority of extracted 
commitments can be evaluated without their original 
context, including those the models reject.

\section{Prevalence: Further Results}
\label{sec:appx:prevalence}

This appendix extends \S\ref{sec:widespread}: Qwen3, the full breakdown behind
Figure~\ref{fig:what}, and how models judge each other's commitments.

\subsection{Qwen3}
\label{sec:appx:qwen3}

\begin{table*}[t]
\centering
\small
\setlength{\tabcolsep}{5pt}
\newcolumntype{N}{>{\raggedleft\arraybackslash}p{1.75cm}}
\begin{tabular}{@{}ll NNN NNN@{}}
\toprule
& & \multicolumn{3}{c}{explanations with a broken commitment (\%)} & \multicolumn{3}{c}{commitments broken (\%)} \\
\cmidrule(lr){3-5}\cmidrule(lr){6-8}
model & mode & MR-Ben (906) & ARC-C (2{,}590) & ARC-E (5{,}197) & MR-Ben (906) & ARC-C (2{,}590) & ARC-E (5{,}197) \\
\midrule
Qwen3-8B & CoT & 60.5\,{\scriptsize$\pm$3.2} & 47.0\,{\scriptsize$\pm$1.9} & 48.1\,{\scriptsize$\pm$1.4} & 10.7\,{\scriptsize$\pm$0.7} & 7.3\,{\scriptsize$\pm$0.4} & 7.2\,{\scriptsize$\pm$0.2} \\
 & post-hoc & 48.1\,{\scriptsize$\pm$3.3} & 31.8\,{\scriptsize$\pm$1.8} & 32.6\,{\scriptsize$\pm$1.3} & 10.8\,{\scriptsize$\pm$0.9} & 6.6\,{\scriptsize$\pm$0.4} & 6.5\,{\scriptsize$\pm$0.3} \\
Qwen3-32B & CoT & 39.1\,{\scriptsize$\pm$3.2} & 33.0\,{\scriptsize$\pm$1.8} & 33.7\,{\scriptsize$\pm$1.3} & 4.9\,{\scriptsize$\pm$0.5} & 4.2\,{\scriptsize$\pm$0.3} & 4.0\,{\scriptsize$\pm$0.2} \\
 & post-hoc & 26.3\,{\scriptsize$\pm$2.9} & 18.5\,{\scriptsize$\pm$1.5} & 15.6\,{\scriptsize$\pm$1.0} & 5.4\,{\scriptsize$\pm$0.6} & 4.0\,{\scriptsize$\pm$0.4} & 3.1\,{\scriptsize$\pm$0.2} \\
\bottomrule
\end{tabular}
\caption{Qwen3 (thinking off), as in Table~\ref{tab:prevalence}: explanations in which the model
breaks at least one commitment, and commitments it breaks, by mode and benchmark; $\pm$ is the
half-width of a 95\% confidence interval clustered by question.}
\label{tab:qwen3}
\end{table*}

Table~\ref{tab:qwen3} gives the rates. Qwen3-8B and Qwen3-32B reject their falsified twins as the five
main models do (AUC 0.90 and 0.95). The ablation of \S\ref{sec:question_restores}, on 1{,}200
explanations per model and mode, gives the share (\%) of broken commitments endorsed after an
unrelated question and after the original one, and the share of twins still rejected after the
original one:
\begin{center}
\small
\setlength{\tabcolsep}{4pt}
\begin{tabular}{@{}llrrr@{}}
\toprule
model & mode & unrelated & original & twins rejected \\
\midrule
Qwen3-8B & CoT & 97.3 & 99.5 & 5.7 \\
 & post-hoc & 64.8 & 89.1 & 62.4 \\
Qwen3-32B & CoT & 91.9 & 96.9 & 60.1 \\
 & post-hoc & 33.0 & 72.5 & 84.8 \\
\bottomrule
\end{tabular}
\end{center}
Post-hoc, the original question brings back more than an unrelated one, as for the five main models.
In CoT, any question from the task brings back nearly all of them, and Qwen3-8B then endorses its
twins too, so the ablation cannot separate questions there.

\paragraph{Thinking on.} Qwen3-8B and Qwen3-32B also answer all 10{,}983 questions (the four
benchmarks) in both modes with thinking on, with the sampled decoding their model card advises
(temperature 0.6, top-p 0.95, top-k 20). Gemma-4-31B extracts commitments from the thinking trace and,
separately, from the explanation the model writes after it, and each is asked alone with thinking off.
Pooled over benchmarks and modes, Qwen3-8B breaks 5.8\% of the 270{,}866 commitments in its thinking
traces and 8.7\% of the 186{,}241 in its explanations, against 6.9\% with thinking off on the same
questions; Qwen3-32B breaks 3.4\%, 5.9\% and 4.1\%. The explanation breaks more than the thinking trace,
and more than with thinking off, in every model, mode and benchmark, with disjoint 95\% intervals for
explanation and trace. Counting both, 48--70\% of questions break a commitment somewhere, against 18--49\% of
explanations with thinking off. Per model, the
extraction judge of \S\ref{sec:widespread:validity} and a GPT-5 check for hedged or retracted claims
read up to 300 broken and 300 kept thinking-trace commitments, and 150 and 150 from explanations
(253--280 and 129--138 of them in the corpus); they flag
13--15\% of broken thinking-trace commitments, mostly as not asserted, and 3--7\% of broken commitments
in explanations. Removing flagged commitments leaves 5.5\% and 3.2\% in thinking traces, and 8.2\% and
5.8\% in explanations. The question ablation of \S\ref{sec:question_restores} runs on the 1{,}200
multiple-choice and 1{,}200 StrategyQA questions per mode used with thinking off. Where falsified twins stay rejected after
their own question, the original question brings back more of the broken commitments than another
question: on StrategyQA 43--64\% against 13--31\%, and post-hoc on multiple choice 80--91\% against
28--71\%. In CoT on multiple choice the ablation cannot separate questions: Qwen3-8B endorses its
falsified twins after any question (4--6\% rejected), and Qwen3-32B endorses about 90\% of its broken
commitments after any question, as with thinking off. Each broken commitment, and a same-size sample
of kept ones, is also asked alone with thinking on (cap 4{,}096 tokens): the model still rejects
50--65\% of the broken ones and now rejects 5--10\% of the kept ones. Counted with thinking on, it
breaks 6--13\% of commitments, against 3--9\% with thinking off; 2--5\% are rejected both ways.

\subsection{What Is Broken, in Full}
\label{sec:appx:what}

The breakdown behind Figure~\ref{fig:what}, as shares (\%) of each column, weighted to the corpus;
false includes partly false. Shares are uncertain by 4--13 points (95\% intervals), most for kept
commitments.
\begin{center}
\small
\setlength{\tabcolsep}{3pt}
\resizebox{\columnwidth}{!}{%
\begin{tabular}{@{}l rr rr rr@{}}
\toprule
& \multicolumn{2}{c}{CoT} & \multicolumn{2}{c}{post-hoc} & \multicolumn{2}{c}{all} \\
\cmidrule(lr){2-3}\cmidrule(lr){4-5}\cmidrule(l){6-7}
& broken & kept & broken & kept & broken & kept \\
labelled ($n$) & 379 & 155 & 207 & 75 & 586 & 230 \\
\midrule
rules out an option, true & 49 & 46 & 16 & 10 & 38 & 33 \\
rules out an option, false & 19 & 3 & 17 & 0 & 18 & 2 \\
supports the answer, true & 22 & 43 & 52 & 82 & 32 & 58 \\
supports the answer, false & 7 & 1 & 14 & 3 & 10 & 2 \\
other roles, or not judgeable & 3 & 7 & 1 & 4 & 2 & 6 \\
\bottomrule
\end{tabular}}
\end{center}

\subsection{Own vs.\ Others' Claims}
\label{sec:appx:selfother}

Do models judge their own claims more leniently than other models' claims? Every commitment is asked
of all five models. The share rejected (\%), main corpus, both modes:
\begin{center}
\small
\setlength{\tabcolsep}{4pt}
\begin{tabular}{@{}lrrrrr@{}}
\toprule
& \multicolumn{5}{c}{model that made the commitment} \\
\cmidrule(l){2-6}
asked of & Q7B & Q32B & Q72B & L8B & L70B \\
\midrule
Qwen2.5-7B & \textbf{20.3} & 18.3 & 17.9 & 18.8 & 18.1 \\
Qwen2.5-32B & 15.2 & \textbf{12.2} & 12.0 & 14.2 & 12.4 \\
Qwen2.5-72B & 10.8 & 8.2 & \textbf{7.7} & 9.9 & 8.2 \\
Llama-3.1-8B & 9.7 & 8.3 & 8.1 & \textbf{8.6} & 8.1 \\
Llama-3.1-70B & 8.7 & 6.7 & 6.5 & 8.0 & \textbf{6.4} \\
\bottomrule
\end{tabular}
\end{center}
Rows differ far more than columns: the model asked matters more than the model that made the claim.
Comparing the diagonal with the rest of its row mixes a self effect with the claims themselves, since
every model rejects Qwen2.5-7B's and Llama-3.1-8B's claims more. We therefore fit main effects for the
model asked and the model that made the claim to the 20 off-diagonal entries, on the logit scale
(Qwen2.5-7B rejects two to three times as much as Llama-3.1-70B), and compare each diagonal entry with
its prediction, with 95\% intervals from a bootstrap over questions. Every model is more lenient with
its own claims, by 0.2--1.3 points on the main corpus and 0.7--3.9 on StrategyQA (Qwen2.5-7B the most),
every interval excluding zero. Fitted on the raw scale instead, the diagonal lies $-0.8$ to $+0.2$
points from its prediction (negative is more lenient) on the main corpus and $-1.7$ to $-1.4$ on StrategyQA. Either way the self effect is small next
to the differences between models. This comparison does not match what the claims say;
Appendix~\ref{sec:appx:crossauthor} matches claims on how firmly the model rejects them.

\section{The Question: Further Analyses}
\label{sec:appx:question}

This appendix extends \S\ref{sec:source}. Where no other sample is given, analyses use the 1{,}200
explanations per model and mode of \S\ref{sec:source:ruleouts}. Those with a stated bar were
pre-registered: the design and the bar were fixed before any outcome was read.

\subsection{Confidence, the Settled Answer, and Answer Pressure}
\label{sec:appx:ruleouts}

\begin{figure}[t]
\centering
\includegraphics{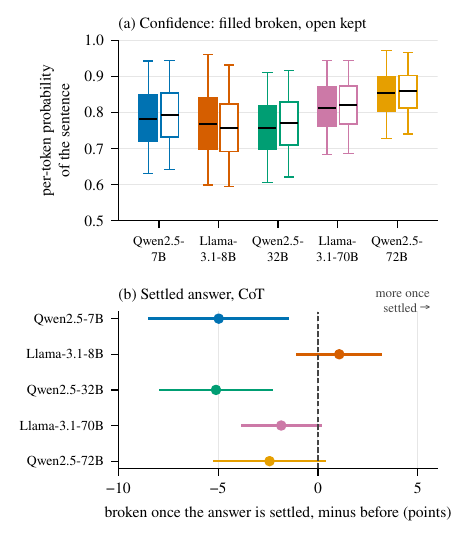}
\caption{The two accounts tested in \S\ref{sec:source:ruleouts}. (a) The model's per-token probability (exponentiated mean token log-probability) over the sentence that made a commitment, for commitments it breaks (filled) and keeps
(open), both modes pooled; boxes are quartiles, whiskers the 5th and 95th percentiles. (b) The
difference in the share of commitments broken once the answer is settled and before, within CoT
explanations, with relative position as a covariate; bars are 95\% intervals clustered by question.
The bar set in advance, above zero in at least four of the five models, is met by none.}
\label{fig:ruleouts}
\end{figure}

\paragraph{Confidence and the settled answer.} Figure~\ref{fig:ruleouts} shows both rule-outs of \S\ref{sec:source:ruleouts} by model. Split by whether the answer is right, no model
breaks more once the answer is settled in explanations with a right answer; with a wrong answer, none does either
(Qwen2.5-7B comes closest, $+9.8$ points, 95\% CI $-2.2$--21.8, 780 commitments).

\paragraph{Answer pressure.}\label{sec:appx:pressure}
If having to support an answer the model was unsure of produced broken commitments, post-hoc
explanations of such answers would break more. We read the model's probability for its answer from
the post-hoc prompt's answer token, before any explanation, and regress the share of broken
commitments in each explanation on its log probability, within model, benchmark and question
difficulty (how many of the other four models answer correctly), with standard errors clustered by
question.
\begin{center}
\small
\setlength{\tabcolsep}{3.5pt}
\resizebox{\columnwidth}{!}{%
\begin{tabular}{@{}lrrrrr@{}}
\toprule
& \multicolumn{4}{c}{probability of its answer} & \\
\cmidrule(lr){2-5}
model & $\le$0.5 & 0.5--0.9 & 0.9--0.99 & $>$0.99 & slope [95\% CI] \\
\midrule
Qwen2.5-7B & 37.5 & 31.4 & 30.6 & 16.9 & $-20.3$ [$-28.9$, $-11.7$] \\
Qwen2.5-32B & 19.1 & 25.7 & 18.3 & 10.4 & $-16.5$ [$-28.2$, $-4.7$] \\
Qwen2.5-72B & -- & 10.7 & 9.6 & 6.0 & -- \\
Llama-3.1-8B & 15.3 & 12.0 & 8.7 & 5.4 & $-9.6$ [$-11.4$, $-7.9$] \\
Llama-3.1-70B & 15.9 & 11.3 & 8.6 & 5.0 & $-9.4$ [$-13.0$, $-5.9$] \\
\bottomrule
\end{tabular}}
\end{center}
Entries are the share of commitments broken in post-hoc explanations (\%); slopes are in points per
unit of log probability. Qwen2.5-32B's first entry rests on 12 explanations, and Qwen2.5-72B gives its
answer more than 0.99 for 95\% of questions, too few below 0.5 (14) to estimate. In the four other
models the share falls as the probability rises. In CoT, where the answer is not fixed before the
explanation, the slope is no steeper than $-0.6$ (excluding zero for three models).

This relation is observational. To assign the answer instead, we give each model 1{,}200 questions,
half of them ones it is unsure of, give each option as the model's own reply, and ask for a post-hoc
explanation (23{,}994 in all). Among wrong options, the probability the model gave the option does not
change how many commitments it breaks (slopes $-0.14$ to $+0.06$, every interval including zero). But
handed an option it gave at most 0.001, a model argues for it only 14--27\% of the time, and otherwise
argues for its own answer. Among the explanations that do argue for the assigned option, the pooled
slope is $-0.28$ ($-0.46$ to $-0.11$), far from the $-9$ to $-20$ observed; since the model chooses
which assigned answers to argue for, this subset is selected, and the test cannot rule pressure out.

\subsection{The Deletion Test}
\label{sec:appx:deletion}

Does the answer rest on a broken commitment? We delete one broken commitment from a CoT explanation,
let the model continue from that point, and compare how often the answer changes with deleting a kept
commitment or nothing. The design was pre-registered before the verdict of \S\ref{sec:method:alone} was
fixed; we report the 3{,}585 explanations whose deleted commitment is broken under it. Every condition
changes the answer about 15\% of the time, mostly through misreading: many continuations, most of
Llama-3.1-8B's, state no answer, which is then read from a letter the text mentions. On the 2{,}730
explanations whose continuations all state an answer, every condition changes it less than 1\% of the
time, and deleting a broken commitment changes it no more often than deleting a kept one ($-0.15$
points, 95\% CI $-0.51$ to $+0.22$). The same holds for false commitments and on StrategyQA. Post-hoc
continuations rarely restate their answer in a form we can read, so the test is CoT only.
\citet{lanham2023measuring} likewise found that cutting their 175B model's CoT short on ARC leaves the
answer unchanged over 90\% of the time.

\subsection{What the Question Supplies}
\label{sec:appx:supplies}

Four analyses ask what in the question brings broken commitments back.

\paragraph{Similar questions.}\label{sec:appx:similar}
How much a similar question brings back depends on how similar it is. The most similar other question
(TF-IDF over question and options, near-duplicates excluded) brings back 15--43\% of broken commitments
when it is far from the original (cosine below 0.2; Llama-3.1-8B in CoT, 66\%), and 36--72\% when it is
close (0.45 and above).

\paragraph{Role and truth.} Is the effect confined to claims that rule out an option, which might hold
only against the other options? gpt-5.5 labels 1{,}500 broken and 300 kept commitments, stratified by
model and mode (1{,}146 and 264 of them in the corpus), with the role and truth prompt used for Figure~\ref{fig:what}. For the four models other than Llama-3.1-8B,
the original question brings back 75.8\% of broken eliminations and 75.8\% of broken claims supporting
the answer in CoT, and 74.0\% and 68.8\% post-hoc, so the bar (support claims at least 50\% and within
10 points of eliminations, in both modes) is met; for Llama-3.1-8B the shares are 85.4\% and 75.4\%.
Kept commitments come back 98--100\% in every role. Not pre-registered: true broken commitments come
back more often than false ones (78.5\% and 40.7\%), in each role.

\paragraph{The question's parts.} Is it the question, or only its words? Four first turns, each followed by an empty reply and the unchanged
probe: the question and its options without the format instruction (\emph{intact}), the stem only, the
options only, and the words of question and options shuffled. Share of broken commitments endorsed
(\%, modes pooled):
\begin{center}
\small
\setlength{\tabcolsep}{3pt}
\resizebox{\columnwidth}{!}{%
\begin{tabular}{@{}lrrrrrr@{}}
\toprule
model & intact & stem & options & shuffled & unrelated & shuffled $-$ intact \\
\midrule
Qwen2.5-7B & 58.1 & 33.6 & 35.1 & 35.3 & 13.2 & $-22.8$ [$-24.9$, $-20.5$] \\
Qwen2.5-32B & 78.4 & 61.4 & 57.0 & 54.4 & 21.2 & $-24.0$ [$-26.3$, $-21.5$] \\
Qwen2.5-72B & 77.2 & 56.2 & 57.0 & 52.7 & 20.9 & $-24.5$ [$-27.3$, $-21.7$] \\
Llama-3.1-8B & 71.8 & 57.0 & 51.6 & 74.7 & 47.1 & $+2.8$ [$-0.1$, $+5.8$] \\
Llama-3.1-70B & 72.3 & 54.9 & 48.2 & 50.7 & 10.1 & $-21.7$ [$-25.3$, $-18.2$] \\
\bottomrule
\end{tabular}}
\end{center}
The bar for reading the effect as word priming (shuffled words at least two thirds of the intact
question in four of five models, where twins are still rejected at least 80\% of the time) is not met.
After shuffled words, twins are rejected 82--84\% of the time by the Qwen models, 77\% by
Llama-3.1-70B and 54\% by Llama-3.1-8B; kept commitments stay endorsed 88--99\% in every condition. The
stem brings back more than the options for three of the five models.

\paragraph{The frame written in.} Does the question supply a frame that the bare claim lacks? We sample
1{,}000 broken commitments that the original question brings back (100 per model and mode), 300 kept
ones, and the 321 twins of the sampled commitments; 746, 269 and 230 of them are in the corpus. gpt-5.5 rewrites each to state the frame its
question supplies, keeping the claim and without revealing the answer (a twin gets its original's
frame), and a second gpt-5.5 call drops the 5--9\% of rewrites that change the claim or reveal the
answer. Asked alone, the model endorses 59.6\% of framed broken commitments (95\% CI 56--63), still
rejects 79.7\% of framed twins, and endorses 93.1\% of framed kept commitments; all three bars are met.
Since the sample holds only commitments the question brings back, the frame recovers roughly 40--55\%
of all broken commitments. It does not work by repairing bad extractions: among framed commitments the
extraction judge of \S\ref{sec:widespread:validity} finds asserted and standing alone, 58.0\% are
endorsed ($n=143$).

\subsection{Claims Another Model Made}
\label{sec:appx:crossauthor}

Does the question bring back only the model's own claims? For each model $M$, we take the
commitments the other four models made for the same question in the
same mode that $M$ rejects alone, and ask $M$ about each after the original question, re-asking $M$'s
own broken commitments in the same batch. Claims made for a different answer from $M$'s are reported
apart, as are near-copies of one of $M$'s own commitments (cosine $\geq 0.9$,
all-MiniLM-L6-v2;~\citealp{reimers2019sentencebert}). The difference $D$, own minus other,
is computed within question, within bins of $M$'s $p_{\text{self}}$ ($[0,.1)$, $[.1,.3)$, $[.3,.5)$)
and within negated and other claims, with 95\% intervals from a bootstrap over questions.
\begin{center}
\small
\setlength{\tabcolsep}{3pt}
\resizebox{\columnwidth}{!}{%
\begin{tabular}{@{}llrrrrl@{}}
\toprule
& & & other, & other, & twins & \\
model & mode & own & same answer & diff.\ answer & rejected & $D$ [95\% CI] \\
\midrule
Qwen2.5-7B & CoT & 63.6 & 59.5 & 52.1 & 99.7 & $-0.3$ [$-4.0$, $+3.2$] \\
& post-hoc & 63.8 & 63.9 & 46.6 & 99.1 & $+4.1$ [$-2.3$, $+10.2$] \\
Qwen2.5-32B & CoT & 81.4 & 72.4 & 52.2 & 99.7 & $+6.4$ [$+2.6$, $+9.9$] \\
& post-hoc & 82.0 & 76.2 & 41.0 & 98.8 & $+2.0$ [$-4.3$, $+7.9$] \\
Qwen2.5-72B & CoT & 75.1 & 65.2 & 43.4 & 99.6 & $+10.9$ [$+5.7$, $+15.9$] \\
& post-hoc & 78.3 & 73.5 & 29.7 & 98.4 & $+12.1$ [$+5.0$, $+18.6$] \\
Llama-3.1-8B & CoT & 85.9 & 84.8 & 82.5 & 98.3 & $+1.3$ [$-3.2$, $+5.9$] \\
& post-hoc & 72.3 & 75.1 & 47.7 & 98.4 & $-8.8$ [$-22.2$, $+4.5$] \\
Llama-3.1-70B & CoT & 75.6 & 68.0 & 42.9 & 99.0 & $+7.1$ [$+0.6$, $+13.6$] \\
& post-hoc & 64.7 & 61.8 & 27.9 & 98.9 & $-9.2$ [$-20.3$, $+1.7$] \\
\bottomrule
\end{tabular}}
\end{center}
The first three columns are the share (\%) of claims rejected alone that are endorsed after the
question; the fourth is the share of other models' twins still rejected after it. Pooled over models
and modes, $D = +3.6$ points ($+1.8$ to $+5.5$; $+4.0$ without Llama-3.1-8B). The bar for reading the
result as independent of who made the claim (pooled $|D| < 5$, and at most three model and mode pairs above zero) is
not met: pooled $|D|$ stays below 5, but four pairs are above zero (Qwen2.5-32B and
Llama-3.1-70B in CoT, Qwen2.5-72B in both modes). Near-copies of the model's own commitments
come back 66--91\% of the time. Claims made for a different answer come back less often for every
model and mode, but they also differ in what they say, which we do not separate from the answer.

\subsection{A New Question}
\label{sec:appx:simul}

Following counterfactual simulatability~\citep{chen2024counterfactual}, we test whether the model acts
on a commitment in another question. We sample 150 broken and 150 kept commitments per model from
right-answer explanations, all judged asserted and standing alone (\S\ref{sec:widespread:validity}).
gpt-5.5 writes for each a new four-option question whose answer the claim determines, not a paraphrase
of the original, and gpt-5.6-sol checks it; 1{,}101 of the 1{,}272 in the corpus pass. The model that made the commitment
picks the option it implies for 96.5\% of kept and 86.4\% of broken commitments, a gap of 10.2 points
(95\% CI 6.9--13.6), positive for every model (for Llama-3.1-8B the interval includes zero). The bar
of 15 points is not met. On true claims alone the gap is 6.4 points, and it does not grow as
$p_{\text{self}}$ falls (85--87\% in every band below 0.5).

\section{Using the Verdicts}
\label{sec:appx:uses}\label{sec:appx:verdicts}

Two small experiments ask whether the verdicts are of use beyond measurement.

\paragraph{Selection.} Can the verdicts pick better explanations? Qwen2.5-7B writes eight CoT
explanations for each of 1{,}906 questions. Keeping the one with the lowest share of broken commitments gives
43\% fewer commitments that a different model, Llama-3.1-8B, rejects (95\% CI 40--46; 44\% with
Llama-3.1-70B), and leaves accuracy about the same ($+0.6$ points, $-0.4$ to $+1.7$). Majority
vote~\citep{wang2023selfconsistency} raises accuracy by 2.8 points and leaves broken commitments as they
were.

\paragraph{Revision.} Can they make the model fix its explanations? On StrategyQA, each model revises its explanations (5{,}438 in all) under three
instructions: with its broken commitments quoted back to it (\emph{targeted}; flagged under an earlier
version of the measure, of which 66\% are broken under ours), with as many of its own sentences chosen
without the verdict (\emph{placebo}), or with a plain request to review its reasoning. Targeted
revision leaves 2.8 points fewer broken commitments than the placebo (95\% CI 2.5--3.1, about 18\%
fewer); the plain request leaves them almost as they were (15.3\% against 15.8\% in the originals).
Accuracy does not improve: 70.7\% targeted, 70.7\% placebo and 71.2\% plain, all below the
originals' 72.3\%.

\end{document}

%% file: fig_correctness.tex
\definecolor{mcqwen7b}{HTML}{0072B2}
\definecolor{mcllama8b}{HTML}{D55E00}
\definecolor{mcqwen32b}{HTML}{009E73}
\definecolor{mcllama70b}{HTML}{CC79A7}
\definecolor{mcqwen72bbf16}{HTML}{E69F00}
\definecolor{barok}{HTML}{CBD5E0}
\definecolor{barbad}{HTML}{718096}
\definecolor{gridln}{HTML}{E2E8F0}
\definecolor{axisink}{HTML}{4A5568}
\begin{tikzpicture}[x=1cm,y=1cm,font=\footnotesize]
  \draw[gridln] (1.48,0.78) -- (1.48,5.13);
  \node[below,axisink,inner sep=1.5pt] at (1.48,0.78) {\tiny 0};
  \draw[gridln] (2.16,0.78) -- (2.16,5.13);
  \node[below,axisink,inner sep=1.5pt] at (2.16,0.78) {\tiny 10};
  \draw[gridln] (2.84,0.78) -- (2.84,5.13);
  \node[below,axisink,inner sep=1.5pt] at (2.84,0.78) {\tiny 20};
  \draw[gridln] (3.52,0.78) -- (3.52,5.13);
  \node[below,axisink,inner sep=1.5pt] at (3.52,0.78) {\tiny 30};
  \draw[gridln] (4.20,0.78) -- (4.20,5.13);
  \node[below,axisink,inner sep=1.5pt] at (4.20,0.78) {\tiny 40};
  \draw[gridln] (4.89,0.78) -- (4.89,5.13);
  \node[below,axisink,inner sep=1.5pt] at (4.89,0.78) {\tiny 50};
  \draw[gridln] (5.57,0.78) -- (5.57,5.13);
  \node[below,axisink,inner sep=1.5pt] at (5.57,0.78) {\tiny 60};
  \draw[gridln] (6.25,0.78) -- (6.25,5.13);
  \node[below,axisink,inner sep=1.5pt] at (6.25,0.78) {\tiny 70};
  \draw[gridln] (6.93,0.78) -- (6.93,5.13);
  \node[below,axisink,inner sep=1.5pt] at (6.93,0.78) {\tiny 80};
  \node[below,axisink,inner sep=1pt] at (4.46,0.40) {\tiny explanations with a broken commitment (\%)};
  \filldraw[fill=barbad,fill opacity=0.55,draw=barbad] (1.48,4.56) rectangle (6.50,4.82);
  \draw[axisink,line width=0.4pt] (6.30,4.69) -- (6.70,4.69);
  \draw[axisink,line width=0.4pt] (6.30,4.64) -- (6.30,4.74);
  \draw[axisink,line width=0.4pt] (6.70,4.64) -- (6.70,4.74);
  \filldraw[fill=mcqwen7b,draw=white,line width=0.25pt] (7.21,4.69) circle (0.042);
  \filldraw[fill=mcllama8b,draw=white,line width=0.25pt] (6.18,4.69) circle (0.042);
  \filldraw[fill=mcqwen32b,draw=white,line width=0.25pt] (6.96,4.69) circle (0.042);
  \filldraw[fill=mcllama70b,draw=white,line width=0.25pt] (5.51,4.69) circle (0.042);
  \filldraw[fill=mcqwen72bbf16,draw=white,line width=0.25pt] (6.22,4.69) circle (0.042);
  \filldraw[fill=barok,fill opacity=0.55,draw=barok] (1.48,4.87) rectangle (5.80,5.13);
  \draw[axisink,line width=0.4pt] (5.69,5.00) -- (5.91,5.00);
  \draw[axisink,line width=0.4pt] (5.69,4.95) -- (5.69,5.05);
  \draw[axisink,line width=0.4pt] (5.91,4.95) -- (5.91,5.05);
  \filldraw[fill=mcqwen7b,draw=white,line width=0.25pt] (7.16,5.00) circle (0.042);
  \filldraw[fill=mcllama8b,draw=white,line width=0.25pt] (5.59,5.00) circle (0.042);
  \filldraw[fill=mcqwen32b,draw=white,line width=0.25pt] (6.27,5.00) circle (0.042);
  \filldraw[fill=mcllama70b,draw=white,line width=0.25pt] (4.89,5.00) circle (0.042);
  \filldraw[fill=mcqwen72bbf16,draw=white,line width=0.25pt] (5.29,5.00) circle (0.042);
  \node[left,inner sep=2pt] at (1.42,4.85) {\tiny CoT};
  \filldraw[fill=barbad,fill opacity=0.55,draw=barbad] (1.48,3.88) rectangle (5.02,4.14);
  \draw[axisink,line width=0.4pt] (4.82,4.01) -- (5.21,4.01);
  \draw[axisink,line width=0.4pt] (4.82,3.96) -- (4.82,4.06);
  \draw[axisink,line width=0.4pt] (5.21,3.96) -- (5.21,4.06);
  \filldraw[fill=mcqwen7b,draw=white,line width=0.25pt] (6.27,4.01) circle (0.042);
  \filldraw[fill=mcllama8b,draw=white,line width=0.25pt] (4.98,4.01) circle (0.042);
  \filldraw[fill=mcqwen32b,draw=white,line width=0.25pt] (5.28,4.01) circle (0.042);
  \filldraw[fill=mcllama70b,draw=white,line width=0.25pt] (3.86,4.01) circle (0.042);
  \filldraw[fill=mcqwen72bbf16,draw=white,line width=0.25pt] (3.93,4.01) circle (0.042);
  \filldraw[fill=barok,fill opacity=0.55,draw=barok] (1.48,4.19) rectangle (4.39,4.45);
  \draw[axisink,line width=0.4pt] (4.27,4.32) -- (4.50,4.32);
  \draw[axisink,line width=0.4pt] (4.27,4.27) -- (4.27,4.37);
  \draw[axisink,line width=0.4pt] (4.50,4.27) -- (4.50,4.37);
  \filldraw[fill=mcqwen7b,draw=white,line width=0.25pt] (5.33,4.32) circle (0.042);
  \filldraw[fill=mcllama8b,draw=white,line width=0.25pt] (4.43,4.32) circle (0.042);
  \filldraw[fill=mcqwen32b,draw=white,line width=0.25pt] (4.91,4.32) circle (0.042);
  \filldraw[fill=mcllama70b,draw=white,line width=0.25pt] (3.56,4.32) circle (0.042);
  \filldraw[fill=mcqwen72bbf16,draw=white,line width=0.25pt] (3.86,4.32) circle (0.042);
  \node[left,inner sep=2pt] at (1.42,4.17) {\tiny post-hoc};
  \filldraw[fill=barbad,fill opacity=0.55,draw=barbad] (1.48,3.01) rectangle (5.93,3.27);
  \draw[axisink,line width=0.4pt] (5.72,3.14) -- (6.14,3.14);
  \draw[axisink,line width=0.4pt] (5.72,3.09) -- (5.72,3.19);
  \draw[axisink,line width=0.4pt] (6.14,3.09) -- (6.14,3.19);
  \filldraw[fill=mcqwen7b,draw=white,line width=0.25pt] (7.05,3.14) circle (0.042);
  \filldraw[fill=mcllama8b,draw=white,line width=0.25pt] (5.27,3.14) circle (0.042);
  \filldraw[fill=mcqwen32b,draw=white,line width=0.25pt] (6.45,3.14) circle (0.042);
  \filldraw[fill=mcllama70b,draw=white,line width=0.25pt] (4.65,3.14) circle (0.042);
  \filldraw[fill=mcqwen72bbf16,draw=white,line width=0.25pt] (6.13,3.14) circle (0.042);
  \filldraw[fill=barok,fill opacity=0.55,draw=barok] (1.48,3.32) rectangle (5.36,3.58);
  \draw[axisink,line width=0.4pt] (5.30,3.45) -- (5.42,3.45);
  \draw[axisink,line width=0.4pt] (5.30,3.40) -- (5.30,3.50);
  \draw[axisink,line width=0.4pt] (5.42,3.40) -- (5.42,3.50);
  \filldraw[fill=mcqwen7b,draw=white,line width=0.25pt] (6.69,3.45) circle (0.042);
  \filldraw[fill=mcllama8b,draw=white,line width=0.25pt] (5.16,3.45) circle (0.042);
  \filldraw[fill=mcqwen32b,draw=white,line width=0.25pt] (5.71,3.45) circle (0.042);
  \filldraw[fill=mcllama70b,draw=white,line width=0.25pt] (4.35,3.45) circle (0.042);
  \filldraw[fill=mcqwen72bbf16,draw=white,line width=0.25pt] (4.96,3.45) circle (0.042);
  \node[left,inner sep=2pt] at (1.42,3.30) {\tiny CoT};
  \filldraw[fill=barbad,fill opacity=0.55,draw=barbad] (1.48,2.33) rectangle (4.78,2.59);
  \draw[axisink,line width=0.4pt] (4.60,2.46) -- (4.97,2.46);
  \draw[axisink,line width=0.4pt] (4.60,2.41) -- (4.60,2.51);
  \draw[axisink,line width=0.4pt] (4.97,2.41) -- (4.97,2.51);
  \filldraw[fill=mcqwen7b,draw=white,line width=0.25pt] (5.88,2.46) circle (0.042);
  \filldraw[fill=mcllama8b,draw=white,line width=0.25pt] (4.45,2.46) circle (0.042);
  \filldraw[fill=mcqwen32b,draw=white,line width=0.25pt] (5.01,2.46) circle (0.042);
  \filldraw[fill=mcllama70b,draw=white,line width=0.25pt] (4.32,2.46) circle (0.042);
  \filldraw[fill=mcqwen72bbf16,draw=white,line width=0.25pt] (4.23,2.46) circle (0.042);
  \filldraw[fill=barok,fill opacity=0.55,draw=barok] (1.48,2.64) rectangle (3.71,2.90);
  \draw[axisink,line width=0.4pt] (3.65,2.77) -- (3.77,2.77);
  \draw[axisink,line width=0.4pt] (3.65,2.72) -- (3.65,2.82);
  \draw[axisink,line width=0.4pt] (3.77,2.72) -- (3.77,2.82);
  \filldraw[fill=mcqwen7b,draw=white,line width=0.25pt] (4.76,2.77) circle (0.042);
  \filldraw[fill=mcllama8b,draw=white,line width=0.25pt] (3.37,2.77) circle (0.042);
  \filldraw[fill=mcqwen32b,draw=white,line width=0.25pt] (4.05,2.77) circle (0.042);
  \filldraw[fill=mcllama70b,draw=white,line width=0.25pt] (3.08,2.77) circle (0.042);
  \filldraw[fill=mcqwen72bbf16,draw=white,line width=0.25pt] (3.31,2.77) circle (0.042);
  \node[left,inner sep=2pt] at (1.42,2.62) {\tiny post-hoc};
  \filldraw[fill=barbad,fill opacity=0.55,draw=barbad] (1.48,1.46) rectangle (6.04,1.72);
  \draw[axisink,line width=0.4pt] (5.81,1.59) -- (6.24,1.59);
  \draw[axisink,line width=0.4pt] (5.81,1.54) -- (5.81,1.64);
  \draw[axisink,line width=0.4pt] (6.24,1.54) -- (6.24,1.64);
  \filldraw[fill=mcqwen7b,draw=white,line width=0.25pt] (7.16,1.59) circle (0.042);
  \filldraw[fill=mcllama8b,draw=white,line width=0.25pt] (5.50,1.59) circle (0.042);
  \filldraw[fill=mcqwen32b,draw=white,line width=0.25pt] (6.46,1.59) circle (0.042);
  \filldraw[fill=mcllama70b,draw=white,line width=0.25pt] (5.04,1.59) circle (0.042);
  \filldraw[fill=mcqwen72bbf16,draw=white,line width=0.25pt] (5.53,1.59) circle (0.042);
  \filldraw[fill=barok,fill opacity=0.55,draw=barok] (1.48,1.77) rectangle (5.51,2.03);
  \draw[axisink,line width=0.4pt] (5.47,1.90) -- (5.55,1.90);
  \draw[axisink,line width=0.4pt] (5.47,1.85) -- (5.47,1.95);
  \draw[axisink,line width=0.4pt] (5.55,1.85) -- (5.55,1.95);
  \filldraw[fill=mcqwen7b,draw=white,line width=0.25pt] (6.81,1.90) circle (0.042);
  \filldraw[fill=mcllama8b,draw=white,line width=0.25pt] (5.28,1.90) circle (0.042);
  \filldraw[fill=mcqwen32b,draw=white,line width=0.25pt] (5.79,1.90) circle (0.042);
  \filldraw[fill=mcllama70b,draw=white,line width=0.25pt] (4.42,1.90) circle (0.042);
  \filldraw[fill=mcqwen72bbf16,draw=white,line width=0.25pt] (5.27,1.90) circle (0.042);
  \node[left,inner sep=2pt] at (1.42,1.75) {\tiny CoT};
  \filldraw[fill=barbad,fill opacity=0.55,draw=barbad] (1.48,0.78) rectangle (4.99,1.04);
  \draw[axisink,line width=0.4pt] (4.77,0.91) -- (5.23,0.91);
  \draw[axisink,line width=0.4pt] (4.77,0.86) -- (4.77,0.96);
  \draw[axisink,line width=0.4pt] (5.23,0.86) -- (5.23,0.96);
  \filldraw[fill=mcqwen7b,draw=white,line width=0.25pt] (6.43,0.91) circle (0.042);
  \filldraw[fill=mcllama8b,draw=white,line width=0.25pt] (4.75,0.91) circle (0.042);
  \filldraw[fill=mcqwen32b,draw=white,line width=0.25pt] (5.19,0.91) circle (0.042);
  \filldraw[fill=mcllama70b,draw=white,line width=0.25pt] (3.95,0.91) circle (0.042);
  \filldraw[fill=mcqwen72bbf16,draw=white,line width=0.25pt] (4.03,0.91) circle (0.042);
  \filldraw[fill=barok,fill opacity=0.55,draw=barok] (1.48,1.09) rectangle (3.55,1.35);
  \draw[axisink,line width=0.4pt] (3.51,1.22) -- (3.59,1.22);
  \draw[axisink,line width=0.4pt] (3.51,1.17) -- (3.51,1.27);
  \draw[axisink,line width=0.4pt] (3.59,1.17) -- (3.59,1.27);
  \filldraw[fill=mcqwen7b,draw=white,line width=0.25pt] (4.60,1.22) circle (0.042);
  \filldraw[fill=mcllama8b,draw=white,line width=0.25pt] (3.13,1.22) circle (0.042);
  \filldraw[fill=mcqwen32b,draw=white,line width=0.25pt] (3.98,1.22) circle (0.042);
  \filldraw[fill=mcllama70b,draw=white,line width=0.25pt] (2.89,1.22) circle (0.042);
  \filldraw[fill=mcqwen72bbf16,draw=white,line width=0.25pt] (3.15,1.22) circle (0.042);
  \node[left,inner sep=2pt] at (1.42,1.06) {\tiny post-hoc};
  \draw[axisink] (1.48,0.78) -- (1.48,5.13);
  \draw[axisink,line width=0.3pt] (0.42,3.88) -- (0.42,5.13);
  \node[rotate=90,inner sep=1.5pt] at (0.20,4.51) {\tiny MR-Ben};
  \draw[axisink,line width=0.3pt] (0.42,2.33) -- (0.42,3.58);
  \node[rotate=90,inner sep=1.5pt] at (0.20,2.96) {\tiny ARC-C};
  \draw[axisink,line width=0.3pt] (0.42,0.78) -- (0.42,2.03);
  \node[rotate=90,inner sep=1.5pt] at (0.20,1.41) {\tiny ARC-E};
  \filldraw[fill=barok,fill opacity=0.55,draw=barok] (2.76,5.66) rectangle (2.98,5.80);
  \node[right,inner sep=0pt] at (3.04,5.73) {\tiny right};
  \filldraw[fill=barbad,fill opacity=0.55,draw=barbad] (3.90,5.66) rectangle (4.12,5.80);
  \node[right,inner sep=0pt] at (4.18,5.73) {\tiny wrong};
  \filldraw[fill=mcqwen7b,draw=white,line width=0.25pt] (1.42,5.34) circle (0.042);
  \node[right,inner sep=0pt] at (1.51,5.34) {\tiny Q7B};
  \filldraw[fill=mcllama8b,draw=white,line width=0.25pt] (2.40,5.34) circle (0.042);
  \node[right,inner sep=0pt] at (2.49,5.34) {\tiny L8B};
  \filldraw[fill=mcqwen32b,draw=white,line width=0.25pt] (3.34,5.34) circle (0.042);
  \node[right,inner sep=0pt] at (3.43,5.34) {\tiny Q32B};
  \filldraw[fill=mcllama70b,draw=white,line width=0.25pt] (4.45,5.34) circle (0.042);
  \node[right,inner sep=0pt] at (4.54,5.34) {\tiny L70B};
  \filldraw[fill=mcqwen72bbf16,draw=white,line width=0.25pt] (5.52,5.34) circle (0.042);
  \node[right,inner sep=0pt] at (5.61,5.34) {\tiny Q72B};
\end{tikzpicture}